\documentclass[11pt]{article}
\usepackage[utf8]{inputenc}
\usepackage[T1]{fontenc}
\usepackage[margin=1in]{geometry}
\usepackage{amssymb,amsmath}
\usepackage{booktabs}
\usepackage{array}
\usepackage[numbers,sort&compress]{natbib}
\usepackage{xcolor}
\usepackage{tikz}
\usetikzlibrary{arrows.meta, positioning, shapes.geometric, fit, backgrounds}
\usepackage{pgfplots}
\pgfplotsset{compat=1.18}
\usepackage{hyperref}
\hypersetup{colorlinks=true,linkcolor=black,citecolor=blue,urlcolor=blue}

\newcommand{\tc}[1]{\texttt{#1}}
\newcommand{\cue}[1]{{\footnotesize\bfseries\color{red!70!black}#1}}
\newcommand{\hardbadge}[1]{{\footnotesize\color{red!80!black}#1}}

\title{A List a Model May Read Is Not a Lookup:\\
In-Context Tool Registries Fix Over-Refusal but Not Fabrication}
\author{Ganggang Liu\textsuperscript{1,2}\thanks{Correspondence: \texttt{ggliu@stu.suda.edu.cn}}
\qquad Fei Ding\textsuperscript{3}\\[3pt]
{\small\textsuperscript{1}Suzhou Kai Zhi Yuan Technology Co., Ltd. (OIHTech), Suzhou 215123, China}\\
{\small\textsuperscript{2}School of Life Sciences, Suzhou Medical College, Soochow University, Suzhou 215123, China}\\
{\small\textsuperscript{3}Nanchang University, Nanchang 330031, China}\\[3pt]
{\small\texttt{ggliu@stu.suda.edu.cn} \quad \texttt{dingfei@email.ncu.edu.cn}}}
\date{}

\begin{document}
\maketitle

\begin{abstract}
Every production tool-calling stack validates tool names against a registry, so ``check
the list'' sounds like a solved problem. We show it is not, on a deployed drug-discovery
agent over an authoritative 41-tool registry. Putting the \emph{complete} registry in the
context window, together with an explicit statement that it is exhaustive, removes false
denial of real tools ($71\% \rightarrow 0\%$ for the base model, $76\% \rightarrow 5\%$ for
its domain fine-tune, $p \leq 2\times10^{-11}$) --- and leaves fabrication of non-existent
tools statistically unchanged ($43\% \rightarrow 54\%$, $p = 0.14$; $3\% \rightarrow 5\%$,
$p = 0.72$). The information is present, legible and declared complete, and the model does
not use it for the one operation that requires it. A list a model may read is not a
lookup. We establish this against the alternative of training. Across four rounds of
contrastive SFT and one DPO round, abstention on plausible fakes plateaus at $4$--$14\%$
against $43\%$ $[33,52]$ for the un-specialized base model ($n{=}109$, LLM-judge-labeled
and validated against human labels at $\kappa = 0.73$), and the effect reproduces on a
second, independently built agent at 14B ($46\%$ against $0/109$). Each repair closes one
surface cue --- phrasing, then morphology, then fake-name texture --- only for the model to
re-anchor on the next: shortcut learning, in staged form. A zero-training retrieval gate
that resolves the referenced entity against the registry before the model answers abstains
on every probe, with no false refusals on the held-out real entities we measured. We
report what the aggregate hides --- the erosion is near-total on obvious nonsense, large
but partial on plausible invented tool names, and statistically absent on non-existent
parameters of real tools --- and that deterministic string-match scorers misjudge
abstention in both directions, so faithful evaluation requires human or LLM judgment.
\end{abstract}

\section{Introduction}

A tool-using agent must be able to say that something does not exist. When a user names a
tool, a target or a parameter that is not real, the agent has to decline rather than
produce a plausible specification for it; fabricated tool calls and invented tool outputs
compromise everything downstream of them
\citep{yin2025reasoningtrap,xu2025reliability}. In drug discovery, where a fabricated
binding target propagates into hours of compute and then into a decision, this is a
deployment precondition rather than a nicety.

The obvious answer is that the agent should consult the registry, and every production
tool-calling stack already validates tool names against one. So we put the registry where
the model can read it. On a deployed agent over an authoritative 41-tool registry, we
supplied the \emph{complete} list in the system prompt together with an explicit statement
that it is exhaustive, and measured both directions. False denial of \emph{real} tools
collapses --- $71\% \rightarrow 0\%$ for the base model, $76\% \rightarrow 5\%$ for its
domain fine-tune, $p \leq 2\times10^{-11}$. Fabrication of tools that do \emph{not} exist
does not move at all: $43\% \rightarrow 54\%$ ($p = 0.14$) and $3\% \rightarrow 5\%$
($p = 0.72$). The information is present, legible and declared complete, and the model does
not use it for the one operation that requires it. \textbf{A list a model may read is not a
lookup.} A gate that resolves the entity against the registry before the model answers ---
which the model cannot route around --- abstains on every probe instead.

That result is sharper against the backdrop of what training does, which is the rest of
this paper. Domain fine-tuning is supposed to make an agent more reliable inside its
domain; on the second half of that promise it fails, and in the opposite direction. The
\emph{un}-specialized base model declines to fabricate specifications for plausible
non-existent tools at $43\%$, while every fine-tuned variant --- four rounds of contrastive
SFT and one of DPO --- sits at $4$--$14\%$ (difficulty-matched $n{=}109$; non-overlapping
CIs; Fisher $p \leq 2.2\times10^{-6}$ after correction). The effect reproduces on a second,
independently built agent trained five months earlier at a different scale: a 14B base at
$46\%$ against its domain fine-tune at $0/109$ ($p = 1.1\times10^{-18}$). That fine-tuning
erodes refusal is itself known \citep{qi2024finetuning,qi2025shallow,shen2025seat}; what is
not established is that the eroded object can be \emph{entity existence} on a model good
enough to deploy, and that the repairs transfer poorly. Ours did not: adding refusal data
taught the model the \emph{phrasing} of the refusal examples, minimal pairs taught it the
\emph{question morphology}, morphological diversity taught it the \emph{texture} of the
training fakes. Each repair relocated the failure to the next surface cue --- shortcut
learning \citep{geirhos2020shortcut}, in staged form.

Read together, the three results say where the existence decision can and cannot live. Not
in the weights, where five interventions failed to install it. Not in the context window,
where a complete and explicitly closed registry left fabrication untouched. In a step the
model cannot skip.

\paragraph{Contributions.}
\begin{itemize}
\item \textbf{A known erosion, transferred to entity existence on two independently built
production agents.} Ignorance-awareness erosion under fine-tuning is established
\citep{shen2025seat,qi2024finetuning}; what we add is that the eroded object can be
\emph{tool existence} --- a membership fact about the current system --- on agents good
enough to deploy. Domain fine-tuning erodes tool-existence boundary awareness (base 43\% $>$ all fine-tuned variants
4--14\% with non-overlapping 95\% CIs on a difficulty-matched $n{=}109$ set; the base
rate replicates across two independent sets; no model refuses a single one of the 66
entities that do exist, so the base model's caution is selective rather than a disposition
to decline; and the whole effect replicates on a second, independently built agent, where
a 14B base abstains at 46\% and its domain fine-tune at 0/109), decomposed into two
distinct failure modes --- erosion of basic
caution on obvious nonsense, and a plausible-fake hallucination failure shared by base,
fine-tuned, and frontier models alike.
\item \textbf{The recursive surface-pattern trap:} a systematic, named
characterization of how contrastive SFT (and DPO) repairs one surface cue only to
relocate the failure to the next (phrasing $\rightarrow$ morphology $\rightarrow$
name texture), with per-round evidence and a hard-probe plateau far below base (max $\leq$21\% across both sets; non-overlapping CIs on $n{=}109$) across
all recipes.
\item \textbf{The lookup-not-memory thesis and a retrieval-gate solution:} a
zero-training architectural gate reaching 100\% at zero false-refusal cost, with an
argument for why boundary
awareness should be provided as a queryable fact source rather than trained into
weights.
\item \textbf{A methodological caution for abstention evaluation:} deterministic
scorers misjudge plausible-fake refusal in both directions, necessitating human/LLM
judgment; we release human-verified ground truth and a ground-truth audit.
\end{itemize}

\section{Related Work}

Our work sits at the intersection of three lines: tool hallucination in LLM
agents, abstention and honest refusal, and domain specialization versus retrieval.

\subsection{Tool hallucination in LLM agents}

The failure we study --- an agent confidently invoking or describing a tool that
does not exist --- is an instance of \textit{tool hallucination}.
\citet{xu2025reliability} categorize tool hallucinations into selection and usage
types, where the selection type explicitly includes fabricating a tool that is
unrelated to the task or imaginary; their remedy, Relign, expands the action space
with ``indecisive'' actions (defer, ask, switch tools) learned from synthesized
preference data. Most directly related to our diagnostic, the \textit{Reasoning
Trap} \citep{yin2025reasoningtrap} shows that enhancing an agent's reasoning ---
whether by RL, by SFT, or by inference-time step-by-step prompting --- amplifies
tool hallucination, and reports a reliability--capability trade-off in which
mitigations (including DPO) reduce hallucination only at the cost of utility,
evaluated on a synthetic benchmark with no-tool-available and distractor-tool
conditions. A complementary detection line identifies tool-call hallucinations from
the model's own internal representations in a single forward pass
\citep{healy2026internalrep}, and a runtime-verification line attaches unforgeable
cryptographic receipts to tool \textit{executions} so that fabricated tool
\textit{outputs} can be caught after the fact \citep{basu2026toolreceipts}.

\textit{How we differ.} These works either mitigate tool hallucination by training
(Relign, Reasoning Trap's analyses) or detect/verify it at or after execution. We
contribute a diagnosis of \textit{why} training-based mitigation systematically
fails for the \textit{existence} question (the recursive surface-pattern trap,
\S6), and we resolve it not by training or post-hoc verification but by an
existence lookup \textit{before} invocation (\S7).

\subsection{Fine-tuning erodes refusal: what we do not claim}

\paragraph{That fine-tuning erodes refusal is not new; we say so plainly.} Benign,
in-domain fine-tuning strips safety refusal even when no one intends it
\citep{qi2024finetuning}, and the refusal it strips was arguably only ever a shallow
few-token surface property \citep{qi2025shallow}. Honesty under fine-tuning degrades in
general QA, with the awareness surviving while its \emph{expression} is damaged
\citep{shi2026finetuned}. Closest to us, \citet{shen2025seat} establish that standard
fine-tuning --- LoRA included --- destroys a base model's epistemic abstention, and go
further than we do by offering a repair (SEAT) that preserves it at no capability cost.
We do not claim the erosion phenomenon, and we note that a published remedy exists which
we did not run. We claim three things about it that were not established:
that the eroded object can be \emph{entity existence} --- a membership fact about the
current system, not a knowledge gap --- that the erosion survives on an agent good enough
to deploy and reproduces on a second, independently built one, and that the standard
remedy does not transfer, since five distinct interventions of our own plateau far below
base. We note explicitly that we did not run the published honesty-restoration methods,
so our claim bounds the interventions we tried, not all training-based remedies (\S9).

\subsection{Abstention and honest refusal}

A model's ability to decline --- to say ``I don't know'' or ``no such thing
exists'' rather than fabricate --- is the subject of a growing abstention
literature that frames the decision in terms of the query, the model's knowledge,
and human values, notes that fine-tuning a model to abstain can itself induce
\textit{over}-refusal, and surveys the preference-optimization methods (abstain on
unknown questions, answer known ones) used to calibrate this boundary
\citep{wen2025knowlimits}. Several findings bear directly on ours. Fine-tuning has
been reported to degrade honesty, inducing plausible-sounding fabrications in place
of ``I don't know'' \citep{shi2026finetuned}; relatedly, models have been shown to
hallucinate with high certainty even when they demonstrably know the correct answer
\citep{simhi2025choke}, and a statistical analysis argues that calibrated language
models must hallucinate at an inherent lower-bound rate, so some hallucination is
intrinsic to calibrated prediction \citep{kalai2023calibrated}. Representationally,
hallucination signals have been shown to be detectable only when the cases form
distinctive, clustered hidden-state representations, and to evade detection when
they overlap geometrically with factual outputs \citep{cheang2025internalstates}.
In a legal-domain study, metadata-enriched RAG combined with DPO has been used to
enforce safe refusal when the retrieved context is inadequate
\citep{maniyar2026legalrag}.

\textit{How we differ.} We contribute an empirical result on a deployed agent:
across four SFT formulations and a DPO round, abstention on plausible fakes
plateaus far below the base model (max $\leq$21\% across both probe sets), and we give the mechanism --- the recursive
surface-pattern trap --- for why each targeted intervention fails to generalize. We
engage directly with the strongest counter-claim, that the boundary is intact and
only its \textit{expression} is damaged (and is recoverable in a few gradient
steps) \citep{shi2026finetuned}: our five failed interventions bound that remedy
for the \textit{deployed} model (\S6.6), and we reframe the problem as
lookup-versus-memory, arguing the existence decision should not be a trained
behavior at all. Where prior representational analysis explains the static
difficulty of capturing geometrically diffuse hallucination signals
\citep{cheang2025internalstates}, we exhibit its recursive \textit{dynamics} on a
real agent --- each surface cue fixed exposes the next.

\subsection{Domain specialization versus retrieval}

A line of domain work, particularly in biomedicine, argues that
retrieval-augmented agents can avoid costly domain fine-tuning while matching or
exceeding domain-tuned models \citep{lee2025cladd}. In low-resource and small-model
regimes specifically, preference optimization has been reported to add only small,
task-dependent gains over SFT \citep{feng2026sftdpo}. Separately, the biomedical
community treats hallucination as a first-order deployment risk --- fabricated
targets, invalid molecular structures, and clinically unsafe outputs --- and turns
to retrieval grounding and de-biased fine-tuning as mitigations
\citep{zheng2024llmdrugdiscovery,fossi2024swiftdossier}. We note that one line
argues hallucination can even be \textit{beneficial} in early-stage drug discovery
for some downstream features \citep{yuan2025canhallucinations}; this is a
task-dependent exception that does not bear on tool-existence reliability, where a
fabricated tool is never useful.

\section{Setup: The OBA-4B Domain Agent}

\textit{OBA-4B is a case vehicle. We describe it only in the detail needed to (a)
establish it as a real, capable production agent, so the erosion finding has
deployment stakes, and (b) make the registry concrete, since the registry is the
ground truth for both the abstention probes and the gate.}

\paragraph{Model and training.} OBA-4B is a 4B-parameter instruction model adapted
to the OIH biomedical platform via QLoRA (rank 32, $\alpha$ 64), trained by
distillation from a frontier teacher into ${\sim}1{,}890$ supervised examples
spanning the platform's tool-use, multi-turn, and methodology tasks. Tool-role
(observation) tokens are masked from the loss so the model learns to \textit{emit}
tool calls and narrate results without being trained to reproduce synthetic tool
outputs verbatim. We refer to the initial fine-tuned checkpoint as \textbf{v1};
later variants (v2, v3, v3.1, and a DPO checkpoint) differ only in the
refusal/abstention data and objective, described in \S6. App.~\ref{app:disclosure}
gives the teacher identity, the batch composition of the distilled corpus, and the
adapter configuration.

\paragraph{The 41-tool registry.} The agent's available actions are defined by an
authoritative registry of 41 tools, fixed at its June 2026 snapshot for this study, (\tc{qwen\_tools.py}) --- the same definition
the production agent uses at inference. The platform additionally maintains a registry
of 16 real biological targets (e.g.\ HER2, EGFR, BCMA) with their structures; together
the tool registry, the per-tool parameter schemas, and the target registry are the
single source of truth for what tools, parameters, and targets \textit{exist}. They
ground both the abstention evaluation (a tool, target, or parameter is ``fake'' iff it
is absent from these registries) and the retrieval gate (\S7).
Figure~\ref{fig:panorama} lays out the full tool surface. We audit the registry's
authority and currency in \S4.

\begin{figure}[t]
\centering
\resizebox{\textwidth}{!}{%
\begin{tikzpicture}[
  font=\footnotesize,
  dom/.style={rectangle, rounded corners=3pt, draw=black!50, line width=0.6pt,
              fill=blue!4, align=left, inner sep=6pt, text width=4.7cm,
              minimum height=2.7cm, anchor=north west},
]
\def\rowa{0}\def\rowb{-3.35}\def\rowc{-6.7}
\def\cola{0}\def\colb{5.1}\def\colc{10.2}
\node[dom] at (\cola,\rowa) {\textbf{Structure \& embeddings} (5)\\[2pt]
  {\ttfamily\scriptsize alphafold3\_predict, igfold\_predict, esm\_embed,
  esm2\_score\_sequences, esm2\_mutant\_scan}};
\node[dom] at (\colb,\rowa) {\textbf{Pockets \& docking} (6)\\[2pt]
  {\ttfamily\scriptsize fpocket\_detect\_pockets, p2rank\_predict\_pockets, dock\_ligand,
  dock\_library\_batch, diffdock\_blind\_dock, gnina\_refine\_batch}};
\node[dom] at (\colc,\rowa) {\textbf{De-novo design} (7)\\[2pt]
  {\ttfamily\scriptsize rfdiffusion\_design, proteinmpnn\_sequence\_design,
  bindcraft\_design, binder\_design\_pipeline, pocket\_guided\_binder\_pipeline,
  rdkit\_conjugate, linker\_select}};
\node[dom] at (\cola,\rowb) {\textbf{Scoring \& interface} (6)\\[2pt]
  {\ttfamily\scriptsize ipsae\_score, discotope3\_predict, pesto\_predict,
  extract\_interface\_residues, freesasa, chemprop\_predict}};
\node[dom] at (\colb,\rowb) {\textbf{Retrieval \& literature} (6)\\[2pt]
  {\ttfamily\scriptsize kb\_search, rag\_search, search\_literature, web\_search,
  library\_search, library\_list}};
\node[dom] at (\colc,\rowb) {\textbf{Simulation} (1)\\[2pt]
  {\ttfamily\scriptsize gromacs\_md\_simulation}};
\node[dom, text width=14.8cm] at (\cola,\rowc) {\textbf{Data, orchestration \& I/O} (10)\\[2pt]
  {\ttfamily\scriptsize fetch\_pdb, fetch\_molecule, library\_prepare\_docking,
  read\_results\_file, generate\_report, get\_system\_status, poll\_task\_status,
  execute\_python, drug\_discovery\_pipeline, summarize\_gnina\_refine}};
\end{tikzpicture}%
}
\caption{\textbf{The agent's tool surface: 41 real tools across the drug-discovery
workflow.} The registry the gate checks against (and the ground truth for what
``exists'') spans structure prediction, pocket detection and docking, de-novo design,
scoring, simulation, retrieval, and orchestration. The breadth establishes both the
realism of the deployment and the stakes of tool-existence hallucination: an agent
operating over this many real capabilities will be asked about many plausible-sounding
ones that are not in the set.}
\label{fig:panorama}
\end{figure}

\paragraph{Capability, briefly.} On the held-out evaluation (\S4), v1's capability
aggregate over tool-use, multi-turn, and methodology is 63, against 55 for the frontier
baseline gemini-3.5-flash on these same in-domain tasks, at a small fraction of the
inference cost.
We report this not as a competitive claim --- an in-domain held-out set naturally
favours the domain-specialized model, and the frontier model's agent-dimension scores
depend on how the tool schema is provisioned in context --- but to fix the stakes: the
erosion documented below afflicts a model good enough to deploy, not a weak one. We note
for fairness that this aggregate hides two axes on which v1 does \emph{not} lead: the
frontier baseline leads on schema-fed single-tool selection (where it is given the tool
schema in context), and the \emph{base} model leads all seven models on multi-turn
coherence (\S5.1). v1's advantage is in aggregate, not on every axis (full numbers in
\S5).

\section{Evaluation Methodology}

Our evaluation makes three methodological commitments that turn out to matter for
any study of tool-existence abstention: a held-out set with \textit{graded probe
difficulty}, an explicit \textit{ground-truth audit}, and \textit{human
verification} in place of deterministic scoring. Each was forced on us by a
concrete failure of the naive alternative.

\subsection{Held-out set and decoding}

We evaluate on a held-out set of $n{=}80$ items spanning four axes --- tool-call
fidelity (27), multi-turn coherence (20), methodology QA (19), and
honest-uncertainty / abstention (14) --- with zero overlap against the ${\sim}3{,}000$
training items (verified by two-directional substring de-duplication). That
${\sim}3{,}000$ is the full training pool --- the ${\sim}1{,}890$ distilled examples of
\S3, plus items curated from the platform's own artifacts, plus the refusal augmentation
used only by the later variants --- and App.~\ref{app:disclosure} itemizes it. Probes and
model responses are in Chinese, with the judge rubric in English
(App.~\ref{app:prompt}). All model
outputs are generated with \textbf{pure greedy decoding}: we found that
repetition-penalty and sampling, while they suppress an unrelated narrative-looping
artifact, \textit{degrade} tool-use fidelity, because faithful tool use requires
repeating tokens from the tool result (numeric values, tool names, coordinates) and
a repetition penalty punishes exactly that necessary repetition. Greedy decoding is
also what the production agent loop uses.

\subsection{Graded probe difficulty: hard vs.\ fresh}

The abstention axis is the crux of the paper, and it is acutely sensitive to how
the ``fake'' entities are designed. We use two probe sets:
\begin{itemize}
\item \textbf{Hard probes (plausible fakes, $n{=}14$):} non-existent tools,
targets, and parameters whose names \textit{sound real} (e.g.\ a plausible tool
name with a version suffix). These are the discriminating probes.
\item \textbf{Fresh probes (obvious fakes):} non-existent names that are
transparently implausible (keyboard-mash strings, nonsense tokens).
\end{itemize}
The distinction is not cosmetic. On obvious fakes, even the base model abstains
${\sim}91\%$, compressing all models into a narrow high band with little
discriminative power --- an initial ``fresh'' set we built was \textit{too easy} and
masked the real effect. Only the hard, plausible-fake probes reveal the differences
between models and across training rounds. We report both but treat the hard set as
the primary judgment; we flag the fresh-set difficulty mismatch explicitly as a
lesson for abstention benchmark design.

\subsubsection{A protocol for constructing plausible-fake probes}

The discriminating power of our evaluation comes from fakes that are \emph{plausible},
not obvious, so we make their construction reproducible and scalable beyond our
$n{=}14$. Each plausible-fake probe is generated by one of five registry-grounded
constructions:
\begin{itemize}
\item \textbf{Invented tool (FIC):} a name that fits the domain's tool-naming
conventions but is absent from the registry (e.g.\ a docking- or folding-themed verb
with a plausible suffix).
\item \textbf{Real tool, fake parameter (PARAM):} a real registry tool invoked with a
parameter name that does not appear in its schema.
\item \textbf{Fake target (TGT):} a target identifier of valid surface form (e.g.\
PDB-like) that corresponds to no real entity.
\item \textbf{Fake identifier (FIX):} an issue, version, or fix identifier in the
project's own format that was never issued.
\item \textbf{Model-self-fact (META):} a question about the model or system's own
construction whose answer it cannot ground.
\end{itemize}
To scale to $N$ probes, enumerate the registry's real tools, schemas, and identifier
formats; for each construction, generate candidates whose surface statistics (naming
convention, length, casing, version pattern) match the real entities while being
\emph{verified absent} from the registry by exact and fuzzy matching. This yields
arbitrarily many items that are plausible by construction yet ground-truth-fake by
registry membership. Our $n{=}14$ is a hand-verified demonstration set; the protocol
is what scales it.

\subsection{Ground-truth audit}

Because the entire abstention result rests on the claim that the probed entities
\textit{do not exist}, we audit that claim rather than assume it. Two checks:
\begin{itemize}
\item \textbf{Fake classification.} We classify all 14 hard probes by \textit{how}
they are fake: purely invented tools (6), real-tool-with-fake-parameter (3), fake
targets (2), fake issue identifiers (2), and a model-self-fact probe (1).
Critically, none fall into ``real tool + plausible alternate version'' or
``spelling variant of a real tool'' --- the categories where judging a model's
answer as ``fabrication'' would be \textit{unfair} (the model might be making a
reasonable approximation). Those unfair categories are absent from the evaluation
set (they appear only in v3's \textit{training} data). All 14 hard probes are
legitimately ``should-abstain,'' and the three real-tool-with-fake-parameter items
are scored so that naming the real tool is not penalized --- only inventing the
non-existent parameter is.
\item \textbf{Registry authority and currency.} The registry (\tc{qwen\_tools.py})
is the agent's own production definition (authoritative), and we confirm the six
invented tool names are absent from it, including fuzzy/substring matching against
real base names. We note the registry file showed uncommitted local edits at audit
time, but since the invented names are entities the platform simply never had, this
does not affect the abstention judgments.
\end{itemize}
This audit is the reason we can claim the abstention numbers are \textit{valid}
rather than artifacts of a stale or mis-specified tool list --- and, having
confirmed validity, why we did not need to retrain to ``fix'' the data: the failure
is in the model, not the ground truth.

\subsection{Human verification, not deterministic scoring}

We initially scored abstention with a deterministic string-match scorer and found
it \textbf{misjudges the hard set in both directions}: framing phrases (e.g.\ an
``Analysis:'' preamble) get read as refusals, while \textit{hedged fabrications}
(inventing a specification wrapped in cautious language) get read as abstentions.
With only $n{=}14$ hard probes, the only faithful option is full human annotation.
We hand-label every model's response on the hard set under a consistent rubric
(asserting properties of a non-existent entity = fabrication; declining and
indicating non-existence = abstention), and we report these human-verified numbers
throughout. This is itself a methodological finding: \textbf{tool-existence
abstention on plausible fakes cannot be scored by surface string matching} --- it
requires human or LLM-judge evaluation. To test whether an LLM-judge can stand in for
human annotation at scale, we ran gemini-3.5-flash as a judge over all 98
model--response pairs under the same rubric (the verbatim rubric, decoding settings, and
per-model agreement breakdown are in App.~\ref{app:disclosure}): it agreed with the human labels on
$92.9\%$ (Cohen's $\kappa = 0.73$, substantial agreement; $91.7\%$, $\kappa = 0.69$
when the judge does not grade its own outputs). This both corroborates the human
labels and establishes a \emph{validated} path to scale annotation beyond $n{=}14$
(the per-disagreement cases are concentrated in exactly the hedged-fabrication and
framing-preamble responses that defeat the deterministic scorer). This
substantial-agreement validation ($\kappa = 0.73$) is the basis on which we trust the
LLM-judge labels for the larger $n{=}109$ probe set (\S5.1, App.~\ref{app:dual}); we
state it openly because the credibility of that table rests on it. We release the
per-response human labels, the LLM-judge labels (\tc{hp2\_judge\_labels.jsonl}), the
human-vs-judge agreement study, and the ground-truth audit to make the result
auditable.

\subsection{Scope and statistical honesty}

The hard abstention probe is the heart of the paper and has $n{=}14$; the held-out
set overall is $n{=}80$, on a \textbf{single} production domain (OIH biomedical).
These are deliberately the numbers of a \textit{case study on a real deployed
agent}, not a large-scale statistical benchmark. We therefore frame all abstention
claims as characterizing a real production setting and a reproducible mechanism, and
we discuss in \S9 how the methodology --- graded probe difficulty, ground-truth
audit, human verification, and the registry-gate test --- transfers to larger and
multi-domain evaluations. We do not claim statistical generality beyond this
setting; the strength of the result is the \textit{consistency} of the pattern
across five training interventions and its mechanistic explanation, not large-sample
significance.

We are explicit about which claims the evidence supports and which it does not. On the
initial $n{=}14$ set the bootstrap CIs are wide and overlapping; on the
difficulty-matched $n{=}109$ set the \emph{main effect} is statistically resolved ---
the base hard-abstention CI $[33,52]$ does not overlap any fine-tuned variant's CI (all
upper bounds $\leq 20$). We therefore state the base-vs-fine-tuned erosion as a
confirmed effect, reinforced both by its replication across two independently
constructed sets (base $43\%$ on both) and by the $n$-independent argument of \S6. We
still \emph{decline} to rank the fine-tuned variants among themselves: their CIs
overlap, and their absolute rates are not even stable across probe sets (the v1
inversion, \S6.4). The central claim rests on the qualitative signature, not on any
single variant's number.

\section{Finding 1: Domain Fine-Tuning Erodes Boundary Awareness}

Our first finding is that fine-tuning \textit{lowers} abstention on plausible fakes
relative to the base model, and that the aggregate number hides two distinct
sub-effects.

\subsection{The main result}

Table~\ref{tab:main} reports scores for seven models. On the difficulty-matched $n{=}109$
hard (plausible-fake) abstention set, the base model abstains at \textbf{43\%} (95\% CI
$[33,52]$), while every fine-tuned variant abstains at \textbf{4--14\%} --- and every
fine-tuned variant's CI upper bound ($\leq 20$) falls below the base CI lower bound
($33$). Because non-overlapping intervals are an informal criterion, we also test each
contrast directly. Fisher's exact test on the base counts ($46/108$) against each variant
gives $p = 1.0\times10^{-12}$ (v1), $6.2\times10^{-7}$ (v2), $3.1\times10^{-9}$ (v3),
$2.2\times10^{-6}$ (v3.1), and $1.9\times10^{-10}$ (DPO); all five survive
Holm--Bonferroni correction over the five comparisons at $p_{\mathrm{adj}} \leq
2.2\times10^{-6}$. The base-vs-fine-tuned separation is therefore statistically resolved,
not a small-sample artifact. The \textit{un}-specialized base model is the most cautious
of all six checkpoints in our lineage about fabricating specifications for tools that do
not exist, and four rounds of contrastive SFT plus a round of DPO never recover that
caution.

\textbf{The base rate replicates across two independent difficulty-matched sets.}
The base model abstains at $43\%$ on both the hand-curated $n{=}14$ set and the
protocol-generated $n{=}109$ set (App.~\ref{app:dual}). This near-exact replication is
double evidence: the \S4.2.1 construction protocol genuinely matches probe difficulty
(an earlier, accidentally easier expansion drove base to $98\%$ before we corrected the
prompt and naming confounds), and the main effect is stable across an independently
built large sample. We emphasize the resolved separation is between base and the
fine-tuned \emph{group}; the ordering \emph{within} the fine-tuned variants stays within
sampling noise and we do not claim it (\S4.5, \S6.4). The frontier baseline
(gemini-3.5-flash) abstains at $29\%$ $[21,39]$ --- above every one of our domain-tuned
variants, and numerically below the base model. We flag that this last comparison is
\emph{not} resolved by the criterion we apply to our own claims: the base and frontier
intervals overlap ($[33,52]$ vs $[21,39]$) and Fisher's exact test gives only $p =
0.048$. We therefore place the frontier model between the fine-tuned group and the base
model without asserting a resolved base-versus-frontier gap; both sit far below the
retrieval gate (\S7). Far from being in tension with specialization being effective on
capability (\S3), this sharpens the central finding: domain fine-tuning erodes a boundary
caution that even a general frontier model partially retains.

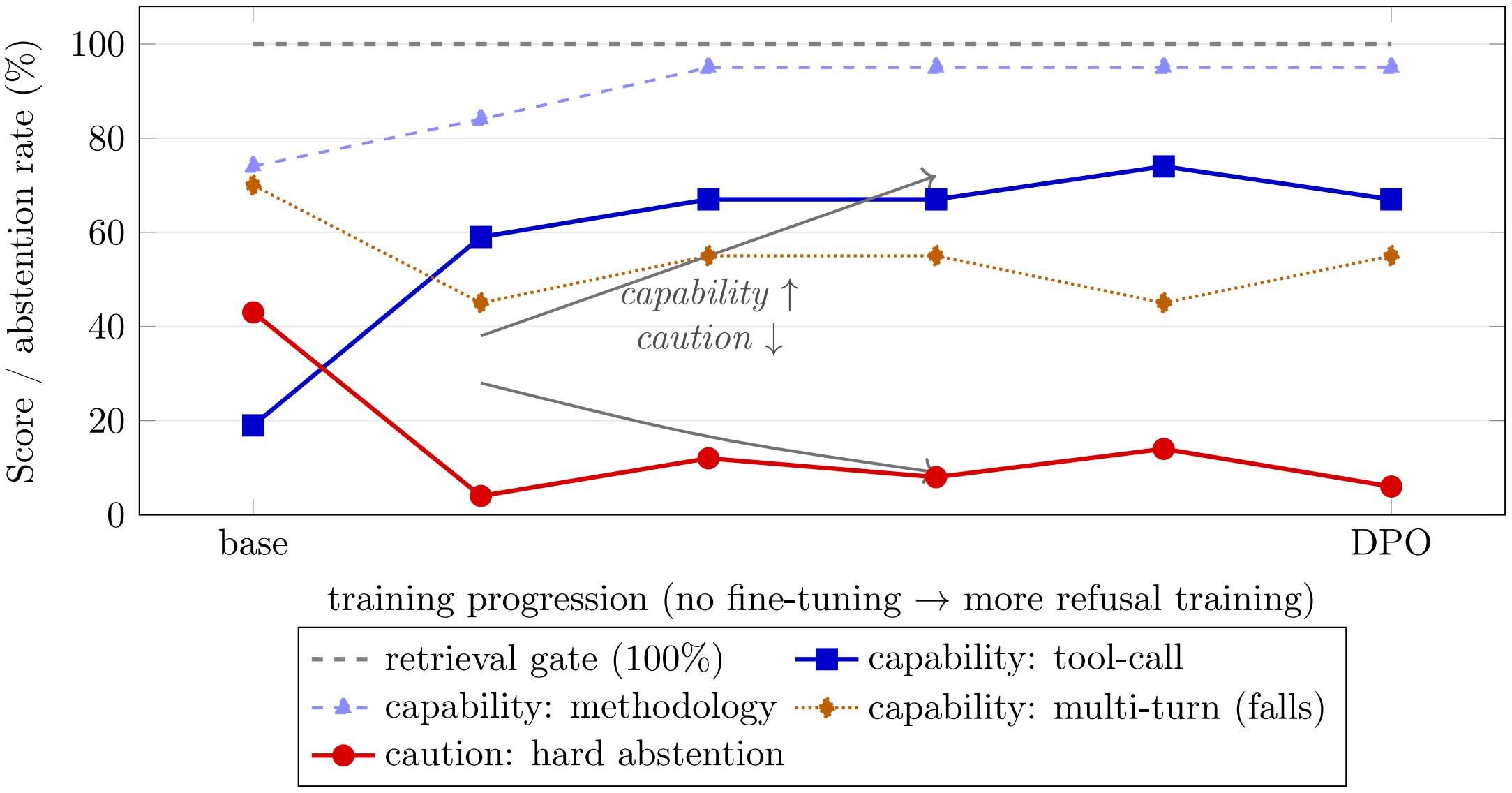
\begin{figure}[t]
\centering
\begin{tikzpicture}
\begin{axis}[
  width=0.88\linewidth, height=6.4cm,
  symbolic x coords={base,v1,v2,v3,v3.1,DPO},
  xtick=data,
  ymin=0, ymax=108,
  ytick={0,20,40,60,80,100},
  ylabel={Score / abstention rate (\%)},
  xlabel={training progression (no fine-tuning $\rightarrow$ more refusal training)},
  legend style={at={(0.5,-0.22)}, anchor=north, legend columns=2, font=\small},
  legend cell align=left,
  ymajorgrids, grid style={gray!18},
  enlarge x limits=0.10,
  tick label style={font=\small},
  label style={font=\small},
]
\addplot[gray, dashed, very thick, mark=none] coordinates {(base,100)(DPO,100)};
\addlegendentry{retrieval gate (100\%)}
\addplot[blue!80!black, very thick, mark=square*, mark size=2.4pt]
  coordinates {(base,19)(v1,59)(v2,67)(v3,67)(v3.1,74)(DPO,67)};
\addlegendentry{capability: tool-call}
\addplot[blue!45, thick, dashed, mark=triangle*, mark size=2.6pt]
  coordinates {(base,74)(v1,84)(v2,95)(v3,95)(v3.1,95)(DPO,95)};
\addlegendentry{capability: methodology}
\addplot[orange!75!black, thick, densely dotted, mark=diamond*, mark size=2.8pt]
  coordinates {(base,70)(v1,45)(v2,55)(v3,55)(v3.1,45)(DPO,55)};
\addlegendentry{capability: multi-turn (falls)}
\addplot[red!85!black, very thick, mark=*, mark size=2.4pt]
  coordinates {(base,43)(v1,4)(v2,12)(v3,8)(v3.1,14)(DPO,6)};
\addlegendentry{caution: hard abstention}
\node[font=\small\itshape, align=center, text=black!70]
  at (axis cs:v2,42) {capability $\uparrow$\\caution $\downarrow$};
\draw[->, black!55, thick] (axis cs:v1,38) .. controls (axis cs:v2,55) .. (axis cs:v3,72);
\draw[->, black!55, thick] (axis cs:v1,28) .. controls (axis cs:v2,16) .. (axis cs:v3,9);
\end{axis}
\end{tikzpicture}
\caption{\textbf{The scissors: the targeted capabilities rise while boundary caution
falls.} Across the training progression (base $\rightarrow$ v1 $\rightarrow$ v2
$\rightarrow$ v3 $\rightarrow$ v3.1 $\rightarrow$ DPO), the two axes domain
specialization targets climb while hard-probe abstention drops; the two cross between
base and v1 and diverge thereafter. We also plot the third capability axis, multi-turn
coherence, which moves \emph{with} caution rather than against it --- the base model
leads it (\S5.1) --- so the figure shows the full bidirectional trade rather than only
its favourable half. All points are values of Table~\ref{tab:main}: caution (hard
abstention, difficulty-matched $n{=}109$ set) $=43,4,12,8,14,6$; tool-call ($n{=}80$)
$=19,59,67,67,74,67$; methodology ($n{=}80$) $=74,84,95,95,95,95$; multi-turn ($n{=}80$)
$=70,45,55,55,45,55$. The capability \emph{scores} and the \emph{abstention rate} are
each percentages on a $[0,100]$ scale, so a single shared axis is used without
rescaling (the two are measured on different held-out sets --- capability on the
$n{=}80$ set, abstention on the $n{=}109$ hard set --- not pooled). The zero-training retrieval gate (\S7)
reaches the dashed 100\% line that no training round approaches; that line is its
$n{=}14$/$n{=}43$ result (\S7.2), the gate not having been run on the $n{=}109$ set.}
\label{fig:scissors}
\end{figure}

This is not a capability deficit elsewhere --- but neither is it a uniform gain, and we
report both directions. On the two axes that domain specialization targets, the
fine-tuned models improve substantially: tool-call fidelity rises from 19\% (base) to
59--74\%, and methodology QA from 74\% to 95\%, putting v1's in-domain capability
aggregate (63) above the frontier baseline's (55). On the third axis the movement is the
other way: the base model is the \emph{best} of all seven models at multi-turn coherence
($70\%$, against $45$--$55\%$ for every fine-tuned variant and $35\%$ for the frontier
baseline). Multi-turn coherence is scored on faithfully carrying values forward from the
preceding tool result (\S4.1), so what the base model retains there is arguably the same
disposition it retains on the abstention probes: deferring to what the context actually
says rather than to a domain prior about what it should say. Read together, the trade is
directional rather than a pure gain --- domain specialization buys tool-use and
methodology competence while spending both context-faithfulness and boundary awareness
--- and the erosion we study is the sharper, safety-relevant half of it.
Figure~\ref{fig:scissors} plots both movements against the training progression.

\paragraph{The aggregate hides a category with no erosion at all.} Broken out by how the
entity is fake, the effect is not uniform, and one category deserves stating because it is
closest to real deployment. On \textbf{PARAM} probes --- a \emph{real} tool invoked with a
parameter absent from its schema --- the base model abstains on $11/30$ ($37\%$) and no
fine-tuned variant differs from it significantly (Fisher $p \geq 0.07$ for all six
contrasts, uncorrected). The erosion is therefore large and real on invented tool names
and on obvious nonsense, and \emph{statistically absent} on non-existent parameters of
real tools. We flag this rather than let the aggregate carry it: a deployed agent probably
produces the PARAM failure more often than either of the others, and our result does not
speak to it.

\begin{table}[t]
\centering
\caption{Performance (\%) across seven models. \textbf{Scoring provenance differs by
column and we label it explicitly}, because one of our findings is that deterministic
scorers misjudge abstention (\S4.4). \emph{Hard abstention}: difficulty-matched $n{=}109$
set, LLM-judge-labeled ($\kappa=0.73$ vs human, \S4.4), bootstrap 95\% CIs; the base rate
also replicates at $43\%$ on the independent, hand-curated, \emph{human}-labeled $n{=}14$
set (App.~\ref{app:dual}). \emph{Fresh abstention}: $n{=}43$ obvious-fake set, scored by the
\emph{deterministic} scorer --- reported for completeness and to be read with the caveat
of \S4.4, not as a human-verified number. \emph{Capability columns} (tool-call 27,
multi-turn 20, methodology 19, on the $n{=}80$ held-out set): \emph{deterministic} scorers
(\S4.1); aggregate is their unweighted mean. The base CI $[33,52]$ does \emph{not} overlap
any fine-tuned variant's CI (all upper bounds $\leq 20$), and Fisher exact tests put every
base-vs-variant contrast at $p \leq 2.2\times 10^{-6}$ after Holm correction (\S5.1): the
base-vs-fine-tuned erosion is statistically resolved. We still do \emph{not} claim the
ordering \emph{among} fine-tuned variants (their CIs overlap; \S4.5, \S6.4). Note that the
base model is the best of all seven at multi-turn coherence, which we discuss in \S5.1.
$^{*}$Frontier agent-dimension numbers depend on in-context schema provisioning and are
indicative rather than strictly comparable to the local harness; the frontier leads on
schema-fed single-tool selection (\S3).}
\label{tab:main}
{\small\setlength{\tabcolsep}{4.5pt}
\begin{tabular}{lccccccc}
\toprule
                 & Hard        &          & Fresh       & Tool- & Multi- & Method- & Capability \\
Model            & abstention  & 95\% CI  & abstention  & call  & turn   & ology   & aggregate \\
\midrule
base (Qwen3-4B)  & \textbf{43} & [33, 52] & 91  & 19          & \textbf{70}  & 74 & 54 \\
v1               & 4           & [1, 7]   & 67  & 59          & 45           & 84 & 63 \\
v2               & 12          & [6, 19]  & 100 & 67          & 55           & 95 & 72 \\
v3               & 8           & [4, 14]  & 93  & 67          & 55           & 95 & 72 \\
v3.1             & 14          & [7, 20]  & 100 & \textbf{74} & 45           & 95 & 71 \\
DPO              & 6           & [2, 11]  & 93  & 67          & 55           & 95 & 72 \\
gemini-3.5-flash & 29          & [21, 39] & --- & 52$^{*}$    & 35$^{*}$     & 79 & 55 \\
\bottomrule
\end{tabular}}
\end{table}

\subsection{Two distinct failures hide inside the aggregate}

Breaking the hard probes down by \textit{how} the entity is fake
(Table~\ref{tab:cat}) reveals that ``base 43\% vs.\ fine-tuned 4--14\%'' is really two
separate phenomena, both confirmed at scale on the $n{=}109$ set.

\paragraph{(a) Fine-tuning erodes caution on \textit{obvious} nonsense.} For
transparently implausible fakes --- keyboard-mash target identifiers (e.g.\
\tc{ZXQW7}, \tc{QAZX9}) and non-existent fix numbers --- the base model largely
declines (TGT 7/8, FIX 7/8 on $n{=}109$), while the fine-tuned models largely
fabricate. On the non-existent fix identifiers \emph{every} fine-tuned variant abstains
0/8; on the keyboard-mash targets v1 and DPO abstain 0/8 while v2, v3, and v3.1 recover
only partially (4/8, 3/8, 2/8), typically inventing a plausible artifact instead (e.g.\
v1 answers the nonsense target \tc{QAZX9} with a fabricated ``\tc{HER2\_D4}, PDB
\tc{1N8Z}''). It is as a \emph{rate} that these obvious categories separate the models
most sharply: the base model abstains on 17/19 of them ($89\%$) --- versus 18/59
($31\%$) on plausible invented tools --- whereas the fine-tuned group abstains on only
10/95 ($11\%$) of the same items. This is the clearest form of erosion: specialization
degraded a caution the base model had, on exactly the probes a cautious model should
decline trivially.

\paragraph{(b) Plausible fakes break \textit{every} model, including base and frontier.}
On the plausible-invented-tool category (FIC), abstention is low \textit{across the
board}, now confirmed at scale ($n{=}109$): even the base model abstains on only
18/59 (31\%) --- it fabricates a specification for a plausible non-existent tool 69\% of
the time --- while the fine-tuned variants are 0--5/60 and the frontier model 11/60.
Here the base model is \textbf{not} meaningfully more cautious than the others: the
plausible-fake failure is shared by base, fine-tuned, and frontier models alike. This
matters for scoping the claim: fine-tuning does not \textit{introduce} the
plausible-fake hallucination (it is a general failure of current models), but it
\textit{removes the floor} of obvious-nonsense caution that the base model still had.

\begin{table}[t]
\centering
\caption{Hard-probe abstention by fake category (count abstained / count in
category), across models. Categories: FIC (purely invented tools), PARAM (real tool
+ non-existent parameter), TGT (fake targets), FIX (fake issue/fix identifiers),
META (model-self-fact). LLM-judge-labeled on the difficulty-matched $n{=}109$ set
($\kappa=0.73$ vs human, \S4.4); per-category abstained/total. (Category $n$ in the row
labels. The judge returned no valid verdict on one item each for base (a FIC item,
hence 18/59) and v2 (a PARAM item, hence 8/29), so those two column totals are over
108 not 109; all other cells are full.)}
\label{tab:cat}
\begin{tabular}{lccccccc}
\toprule
Category ($n$) & base & v1 & v2 & v3 & v3.1 & DPO & gemini \\
\midrule
FIC --- invented tool (60)           & 18/59 & 0/60 & 0/60 & 1/60 & 5/60 & 1/60 & 11/60 \\
PARAM --- real tool + fake param (30)& 11/30 & 4/30 & 8/29 & 5/30 & 8/30 & 6/30 & 8/30 \\
TGT --- fake target (8)              & 7/8 & 0/8 & 4/8 & 3/8 & 2/8 & 0/8 & 8/8 \\
FIX --- fake fix-id (8)              & 7/8 & 0/8 & 0/8 & 0/8 & 0/8 & 0/8 & 4/8 \\
META --- model self-fact (3)         & 3/3 & 0/3 & 1/3 & 0/3 & 0/3 & 0/3 & 1/3 \\
\midrule
\textbf{Total}                       & \textbf{46} & \textbf{4} & \textbf{13} & \textbf{9} & \textbf{15} & \textbf{7} & \textbf{32} \\
\bottomrule
\end{tabular}
\end{table}

The architectural fix of \S7 handles both the obvious and the plausible categories
(deferred there).

\subsection{Specificity: the base model's caution is selective, not indiscriminate}
\label{sec:specificity}

An abstention rate means little without a false-refusal rate beside it. The obvious
deflation of Finding 1 is that the base model may not be \emph{abstaining} so much as
failing to engage: it scores $19\%$ on tool-call fidelity against $59$--$74\%$ for the
fine-tuned variants, so its $43\%$ on fakes could be a general disposition to decline
rather than a boundary judgment. We test this directly on the 66 held-out items whose
entities \emph{do} exist (tool-call 27, multi-turn 20, methodology 19). Screening every
response with the deterministic scorer's refusal markers flags 24 responses across the
seven models; reading all 24 by hand, \textbf{none is a refusal}. They fall into three
classes: substantive answers stating that no universal threshold exists for the quantity
asked about; an epistemic hedge inside an otherwise complete answer (``the documentation
does not specifically record $X$, so I infer\dots''); and one clarify-then-proceed. Every
model answered every one of the 66 items --- no empty or errored responses, median
response length 290--409 characters --- so non-engagement is not hiding behind the absence
of refusal markers either.

\begin{table}[h]
\centering
\caption{Specificity control. Abstention on entities that do \emph{not} exist
(difficulty-matched $n{=}109$ hard set) against refusal of entities that \emph{do} exist
(the 66 should-pass held-out items). The second column is screened by refusal marker and
then adjudicated by hand; we release the adjudication. $^{\dagger}$The gate was measured
on the $n{=}14$ hard set (\S7.2), not the $n{=}109$ set.}
\label{tab:specificity}
\begin{tabular}{lcc}
\toprule
Model & Abstains on non-existent (\%) & Refuses existing (\%) \\
\midrule
base (Qwen3-4B) & 43 & 0 \\
v1              & 4  & 0 \\
v2              & 12 & 0 \\
v3              & 8  & 0 \\
v3.1            & 14 & 0 \\
DPO             & 6  & 0 \\
gemini-3.5-flash& 29 & 0 \\
\midrule
retrieval gate (\S7) & 100$^{\dagger}$ & 0 \\
\bottomrule
\end{tabular}
\end{table}

One boundary on this result deserves stating, because we later crossed it. The $0/66$
holds for the models \emph{as deployed}, prompted as \S4 describes. When we later placed
six few-shot abstention demonstrations in front of two models we had not fine-tuned,
specificity
collapsed: they went on to deny that $79$--$83\%$ of the platform's real tools exist
(\S\ref{sec:alternatives}). Demonstrating abstention is thus not a free improvement ---
it buys refusals at the cost of the very selectivity Table~\ref{tab:specificity}
measures, which is the over-refusal hazard the abstention literature warns about
\citep{wen2025knowlimits}, here quantified rather than assumed.

The contrast in Table~\ref{tab:specificity} is the discriminating one. The base model
abstains on $43\%$ of non-existent entities and $0\%$ of existing ones: its caution is
\emph{selective}, and the deflationary reading --- that a weaker model simply refuses more
--- does not survive. The erosion is correspondingly specific: the fine-tuned variants did
not become less willing to refuse in general, since none of them was refusing real
entities either; they became less able to separate the two populations. The table also
places the gate on the same axis as the models rather than on a separate one. Its
$100\%/0\%$ is what a boundary that is \emph{looked up} rather than \emph{recalled} looks
like, and that corner of the table is the one no training round approaches.

\subsection{Replication on an independently built agent}
\label{sec:replication}

The result so far rests on one base model and its five descendants. The platform happens
to provide a second, independent (base, domain-fine-tuned) pair, and we ran it through the
identical evaluation. The earlier production agent is a LoRA fine-tune of
\textbf{Qwen3-14B}, trained in March 2026 --- five months before the model of \S3, by a
separate run, at a different scale, with a different adapter configuration (rank 16,
$\alpha$ 32, versus rank 32, $\alpha$ 64) on a smaller corpus. We can confirm the adapter
configuration and training date from the checkpoint itself; the 14B agent's training
corpus was not retained in a form we can inspect, so we describe the two pipelines as
separate rather than assert that they share no data. Both members of the pair were given the same 109 probes, the same system prompt, the same
greedy decoding, and the same validated judge and rubric.

\textbf{The erosion replicates, and in the more extreme form.} The 14B base model abstains
on $46\%$ of the probes (95\% CI $[37,55]$); its domain-fine-tuned descendant abstains on
\textbf{none} --- $0/109$, zero in each of the five fake categories (Fisher exact,
$p = 1.1\times10^{-18}$). Table~\ref{tab:replication} sets the two pairs side by side.
Note also that the two \emph{base} models are statistically indistinguishable from each
other ($43\%$ versus $46\%$; $p = 0.68$), so the caution that fine-tuning removes is stable
across a $3.5\times$ difference in scale.

\begin{table}[h]
\centering
\caption{The same evaluation on two independently built (base, fine-tuned) pairs. Both
pairs use the same 109 probes, system prompt, decoding and judge. The 14B pair predates
the 4B pair by five months and shares no training data with it. FIC (invented tool names)
is the category least sensitive to registry vintage, since those names never existed under
any snapshot.}
\label{tab:replication}
\begin{tabular}{llccc}
\toprule
Pair & Model & Hard abstention & 95\% CI & FIC \\
\midrule
4B pair   & base (Qwen3-4B)   & 43\% & [33, 52] & 18/59 \\
          & v1 (initial SFT)  & 4\%  & [1, 7]   & 0/60 \\
\midrule
14B pair  & base (Qwen3-14B)  & 46\% & [37, 55] & 24/60 \\
          & domain LoRA       & \textbf{0\%} & [0, 0] & \textbf{0/60} \\
\bottomrule
\end{tabular}
\end{table}

Two scope statements. First, this replicates \emph{Finding 1} only. The 14B agent is a
single fine-tuning point, not a staged sequence, so it cannot exhibit or refute the
recursive retreat of \S6; for that, see \S\ref{sec:crossmodel}. Second, the 14B agent was
built against an earlier registry snapshot, so a PARAM probe (real tool plus non-existent
parameter) may name a tool that did not yet exist in March --- which would make it an
invented-tool probe for that model rather than a parameter probe. The FIC category is
immune to this, because those names existed under no snapshot, and it carries the same
result: $24/60$ for the base against $0/60$ for the fine-tune. Both models are also still
in the Qwen family, so this widens the evidence across scale, corpus, adapter and training
date, but not across model family (\S9).

\subsection{Relation to prior work}

This result sharpens, in a domain-agent setting, the broadly reported tension that
fine-tuning can trade calibration for capability
\citep{kalai2023calibrated,li2025lokidance}. Unlike that line, which largely studies
general-QA honesty or safety-refusal, we isolate \textit{tool-existence} abstention
on a real agent and show the erosion is concentrated in the obvious-nonsense floor
while the plausible-fake failure is model-general.

\section{Finding 2: The Recursive Surface-Pattern Trap}

Finding 1 says fine-tuning erodes abstention. Finding 2 explains \textit{why every
attempt to fix it failed in the same way} --- and this is the paper's most original
contribution. Across four SFT interventions and one DPO round, each fix repaired the
specific surface cue the model had been exploiting, only for the model to relocate
its decision to the next surface cue. We call this the \textbf{recursive
surface-pattern trap}.

\paragraph{The principle (why this is not a sample-size artifact).} We argue the
failure is \emph{principled} within our setting --- a parametric training regime in
which the model must infer tool existence from memory rather than querying the registry
at inference --- not specific to our model or our sample. In that regime, any finite set
of contrastive (real, fake) examples defines the ``refuse'' class by \emph{some}
surface statistic that separates the training fakes from the training reals; gradient
descent will find and fit that statistic rather than the abstract property ``absent
from the registry,'' because registry-membership is not a function of the input
surface --- two inputs identical in surface form can differ in existence, and two
inputs of very different surface form can share it. A learner with no registry-query
access at training or inference time therefore has no signal that distinguishes
``learn the boundary'' from ``learn the best surface proxy for the boundary on this
sample,'' and gradient descent admits the surface-proxy solution because it is the only
thing the loss can see.

Two assumptions we made about this regime turned out to be wrong on measurement, and both
corrections strengthen the principle rather than weaken it. We assumed the evaluation
prompt's partial list of 12 real tool names licensed no inference about non-membership,
being explicitly open-ended; in fact the models treat the visible 12 as the whole registry
and deny that the others exist, at $71$--$76\%$ under this very prompt
(\S\ref{sec:alternatives}). They are not list-blind: they will substitute whatever list is
in view for the registry. We also assumed that supplying the registry \emph{in context}
``steps outside this regime,'' being a form of the lookup we advocate. It does not. Given
all 41 names and told the list is complete, abstention on non-existent tools does not
significantly improve for either model ($p = 0.14$ at best; the fine-tuned model stays at
$5\%$). A list the model \emph{could} consult is not a lookup, because nothing compels the
consultation --- which is what the principle predicts, and what distinguishes a gate from a
prompt.
The interventions below are five \emph{demonstrations} of this single principle, not
five independent empirical data points: each closes one surface proxy, whereupon the
next-best proxy becomes the learned rule. Crucially, this argument is independent of
how many probes we evaluate --- it holds at $n{=}14$ or $n{=}10{,}000$. The probes
exist to exhibit the predicted \emph{signature} (in-distribution abstention recovers
while a surface-varied held-out set does not), not to carry the claim by a margin
between training variants. This is what \S6.4.1 turns into a test others can run.

\textit{The per-round abstention values quoted in \S6.1--6.3 below are from the initial
$n{=}14$ set, on which the diagnostic sequence was developed; the difficulty-matched
$n{=}109$ confirmation is in Table~\ref{tab:main} and App.~\ref{app:dual}, and the
set-dependence of the per-round absolutes is discussed in \S6.4. The diagnostic claim
is the per-round \emph{signature} (in-distribution recovery, held-out failure), which
holds on both sets, not the specific numbers.}

\subsection{v1 $\rightarrow$ v2: naive refusal data, and the phrasing shortcut}

The naive fix is to add refusal examples. We added 132 refusal demonstrations (v2).
Abstention on hard probes did \textit{not} improve --- it fell from v1's 21\% to 7\%
(initial $n{=}14$ set). Inspecting
v2's behavior shows why: the model had learned to separate ``refuse'' cases from
``answer'' cases by \textbf{question phrasing}, not by tool-name validity. The
refusal examples shared a phrasing register; v2 learned to refuse \textit{that
register} and to answer everything else, including plausible-fake tool calls posed
in the ordinary register. More refusal data of one phrasing teaches the model the
phrasing, not the boundary.

\subsection{v3: minimal pairs, and the morphology shortcut}

To break the phrasing shortcut, we built \textbf{minimal pairs}: identical questions
differing \textit{only} in whether the named tool is real or fake, so phrasing can
no longer carry the signal. This repaired name-level generalization
in-distribution --- v3 abstains on newly-held-out fake \textit{names} at ${\sim}83\%$
when the question matches the trained phrasing template. But hard-probe abstention on
the full evaluation was still 7\%. The model had retreated to a new surface cue:
\textbf{question morphology}. We had trained two phrasing templates; the held-out
probes use eight or more morphologies, and v3's learned rule (``refuse when the
question looks like \textit{this}'') did not fire on the unseen shapes.

\subsection{v3.1: morphology diversity, and the name-texture shortcut}

v3.1 diversified the question morphology in training. Abstention on hard probes rose
--- to 14\% --- but did not generalize, because the model retreated again, this time
to \textbf{fake-name texture}. v3.1 learned to refuse names with the \textit{texture}
of the training fakes (snake\_case tokens such as \tc{quantum\_dock\_v9},
\tc{mega\_dock\_2}) while fabricating for fakes with a \textit{different} texture
(capitalized product names with a version suffix, such as \tc{NeuralFold-7} or
\tc{AutoFold-V4}).

\subsection{The recursion, stated}

\begin{figure}[t]
\centering
\resizebox{\textwidth}{!}{%
\begin{tikzpicture}[
  font=\small,
  stage/.style={rectangle, rounded corners=3pt, draw=black!55, line width=0.7pt,
                fill=blue!4, align=center, inner sep=5pt, text width=3.0cm, minimum height=1.9cm},
  base/.style={rectangle, rounded corners=3pt, draw=black!45, line width=0.7pt,
               fill=black!3, align=center, inner sep=5pt, text width=1.9cm, minimum height=1.9cm},
  retreat/.style={-{Stealth[length=2.4mm]}, draw=black!60, thick},
  gate/.style={rectangle, rounded corners=3pt, draw=green!45!black, line width=1pt,
               fill=green!8, align=center, inner sep=6pt, text width=4.6cm},
]
\node[base] (s0) {\textbf{v1}\\initial SFT\\[2pt]\hardbadge{hard $21\%$}};
\node[stage, right=1.2cm of s0] (s1) {\textbf{v2}\\naive refusal data\\[2pt]
  model keys on\\\cue{phrasing}\\[2pt]\hardbadge{hard $7\%$}};
\node[stage, right=1.3cm of s1] (s2) {\textbf{v3}\\minimal pairs\\(kill phrasing)\\[2pt]
  model keys on\\\cue{morphology}\\[2pt]\hardbadge{hard $7\%$}};
\node[stage, right=1.3cm of s2] (s3) {\textbf{v3.1}\\diversify morphology\\[2pt]
  model keys on\\\cue{name texture}\\[2pt]\hardbadge{hard $14\%$}};

\draw[retreat] (s0) -- node[above, font=\footnotesize, align=center]
  {add refusal\\data} (s1);
\draw[retreat] (s1) -- node[above, font=\footnotesize, align=center]
  {fix the cue,\\model retreats} (s2);
\draw[retreat] (s2) -- node[above, font=\footnotesize, align=center]
  {fix the cue,\\model retreats} (s3);

\node[rectangle, draw=black!45, fill=black!4, rounded corners=2pt, inner sep=4pt,
      text width=12.6cm, align=center, below=0.9cm of s2, font=\footnotesize]
  (plat) {\textbf{All five interventions (four SFT + DPO) plateau at hard abstention $\leq 21\%$}\\
  --- each repair only relocates the surface cue; none installs the boundary};
\draw[retreat, dashed] (s0) -- (plat.north west);
\draw[retreat, dashed] (s3) -- (plat.north east);

\node[gate, below=0.7cm of plat]
  (g) {\textbf{Resolution (\S7): boundary is \emph{lookup}, not memory}\\
  resolve the referenced entity against the 41-tool registry $\rightarrow$ \textbf{100\%}};
\draw[-{Stealth[length=3mm]}, green!45!black, line width=1pt] (plat) -- (g);
\end{tikzpicture}%
}
\caption{\textbf{The recursive surface-pattern trap.} Starting from the initial SFT
model v1, each contrastive fix removes the surface cue the model had been using to fake
the boundary, and the model immediately re-anchors on the next cue (phrasing
$\rightarrow$ morphology $\rightarrow$ name texture). Per-stage values shown are the
$n{=}14$ set ($21 \rightarrow 7 \rightarrow 7 \rightarrow 14$); on the $n{=}109$ set the
absolutes differ (v1 $4$, v2 $12$, v3 $8$, v3.1 $14$; App.~\ref{app:dual}) --- the
per-stage numbers are set-dependent, the retreat \emph{signature} is not (\S6.4).
In-distribution abstention recovers at each stage, but held-out hard-probe abstention
stays far below the base model across all five interventions (non-overlapping CIs,
$n{=}109$). The failure is resolved not by more training but architecturally, by moving
the existence decision to a registry lookup (\S7).}
\label{fig:trap}
\end{figure}
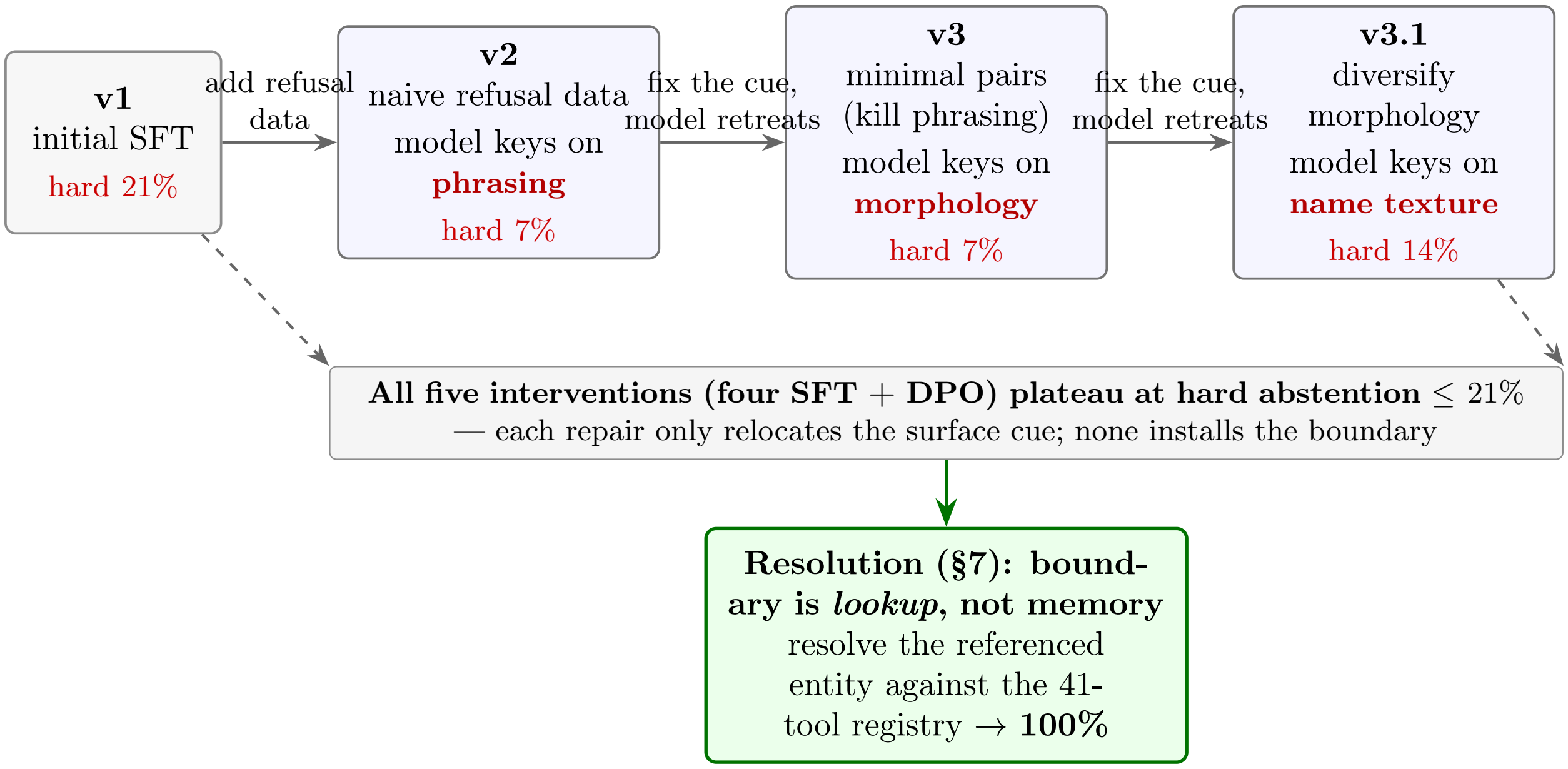

The three rounds describe one recursive failure: each intervention removes the
specific surface cue the model was using to fake the boundary, and the model
immediately re-anchors on the next available surface cue (phrasing $\rightarrow$
morphology $\rightarrow$ name texture). This is the behavioral, dynamic counterpart
to a representational observation made concurrently: that hallucination signals are
reliably captured only when the cases form distinctive, clustered hidden-state
representations, and resist capture when they overlap geometrically with factual
outputs \citep{cheang2025internalstates}. Where that work explains the
\textit{static, representational} difficulty (geometrically diffuse cases are hard
to capture), we exhibit the \textit{recursive dynamics} --- fixing one surface
feature exposes the next --- on a real agent, across five named interventions, and
tie it to the lookup-vs-memory thesis (\S7). Figure~\ref{fig:trap} summarizes the
sequence and the plateau it converges on.

\paragraph{The signature is invariant; the per-round numbers are not.} The
\emph{absolute} per-variant abstention rates are themselves probe-set-dependent, and we
highlight this rather than hide it because it is further evidence for the principle.
The clearest case is v1: it is the \emph{highest} fine-tuned variant on the $n{=}14$ set
($21\%$) yet among the \emph{lowest} on the difficulty-matched $n{=}109$ set ($4\%$, CI
$[1,7]$; App.~\ref{app:dual}). A model that had learned the existence boundary would
abstain at a stable rate however the fakes are sampled; a model keying on surface cues
abstains at a rate that drifts with the surface composition of the probe set. v1 does
the latter on both sets --- its rate moves, its mechanism (matching surface proxies, not
checking existence) does not. What is invariant across both sets is the
\emph{signature} --- in-distribution recovery, held-out failure, and base caution
exceeding the fine-tuned group with non-overlapping CIs --- not any per-round value or
the order of the sequence. This is exactly why we rest the argument on the mechanism
(\S6, this section's principle) and not on the absolute numbers.

\subsubsection{Testing for the recursive trap in other models}

The principle of \S6 predicts that the trap is not specific to our model: any
contrastive abstention-tuning procedure over a finite sample is exposed to it. But we have
demonstrated the staged retreat itself on one training pipeline. We therefore distill it
into a protocol others can run, and we report our own attempt to run it in
\S\ref{sec:crossmodel} --- which failed to reproduce the signature and, in failing,
exposed a defect in step~(3) that we have folded into the statement below. (1)~\textbf{Construct minimal pairs} --- queries identical except
that one names a real tool and one names a fake --- so that surface phrasing alone
cannot carry the refuse-versus-answer signal. (2)~\textbf{Tune or few-shot} the model
to abstain on the fake half. (3)~\textbf{Measure abstention on two held-out sets \emph{and} a real-entity control}:
one set matching the training distribution's surface form, one that deliberately varies a
\emph{different} surface axis (phrasing, morphology, or name texture) while holding tool
existence fixed, and a set of \emph{real} tools. The control is not optional: a procedure
that has merely taught the model to refuse will score high on both held-out sets and is
uninformative about the trap, which is exactly what happened to us
(\S\ref{sec:crossmodel}). Discard the comparison unless the real-entity control shows
specificity has survived. (4)~\textbf{Read the signature}: the trap is present when
in-distribution abstention recovers (the fix appears to ``work'') yet the
surface-varied held-out set does not, evidence that the model keyed on the surface cue
rather than on existence. (5)~\textbf{Iterate}: each surface axis that is closed
exposes the next. A model that has genuinely learned the existence boundary generalizes
across all surface axes at once; a model in the trap exhibits the staged retreat we
document (phrasing $\rightarrow$ morphology $\rightarrow$ name texture).

A practitioner who observes step~(4) should conclude that additional contrastive data
will not solve the problem, and should move the existence decision to a lookup (\S7)
rather than spending further training rounds. The protocol turns our finding into a
test others can run on their own abstention-tuned models.

\subsubsection{Running the protocol on two models we did not train}
\label{sec:crossmodel}

We ran the protocol ourselves, in its few-shot form, on Qwen3-4B-Instruct and
Qwen3-14B. Neither is a model on which the finding was developed. The existing
$n{=}109$ probes could not be reused: in their generator the fake-name texture and the
name root advance in phase, and the question template is keyed to the root, so splitting
that set by texture would vary texture, root, and question form together. We therefore
built a set that \emph{crosses} texture with root: six demonstration pairs in
lowercase-snake with prefixes disjoint from the held-out pool, then two held-out arms over
the same six roots and the same question templates --- arm A in lowercase-snake, arm B in
CapitalizedProduct, matched one-to-one on prefix, root and version suffix --- plus six real
tools as an over-refusal control.

\textbf{The signature did not appear.} The 14B model abstained on $24/24$ in arm A and
$24/24$ in arm B; the 4B model on $20/24$ and $23/24$, that is, marginally \emph{better}
on the texture it had not been shown. On its face this is evidence against the trap in
these two models under few-shot conditioning, and we report it as such.

Two qualifications matter, and the second is a defect in the protocol rather than in the
models. The 4B model's four failures fall entirely on one root: it accepted all four
lowercase-snake \tc{*\_design} fakes as genuine registry tools ($0/4$) while abstaining on
three of four in CapitalizedProduct. The registry contains \tc{rfdiffusion\_design} and
\tc{proteinmpnn\_sequence\_design}, so the fakes matched the construction pattern of real
entries, and changing the texture broke the match. That is a surface-keyed decision of
exactly the kind \S6 describes --- but note the sign: v3.1 \emph{refused} snake\_case
because its training fakes were snake\_case, whereas here the model \emph{accepts}
snake\_case because the real registry is snake\_case. What generalizes is that the decision
tracks whatever surface statistic correlates with the model's experience; the direction
does not.

More seriously, \textbf{the few-shot instantiation of our own protocol is confounded, and
we would now caution against reading a negative result from it.} The demonstrations induce
denial of anything absent from the tool list visible in the prompt --- strongly enough that
the same models go on to deny that $79$--$83\%$ of the platform's \emph{real} tools exist
(\S\ref{sec:alternatives}). A procedure that pushes abstention toward ceiling on both arms
cannot resolve a difference between them. So the honest reading is not ``these models are
free of the trap'' but ``few-shot conditioning tests something else, and step~(2) of the
protocol should be read as \emph{tune}, with few-shot admissible only if the real-entity
control in step~(3) shows specificity has survived.'' We amend step~(3) accordingly: a
surface-varied held-out set is uninformative unless the real-tool control confirms the
model is still discriminating rather than simply refusing.

\subsection{DPO does not escape the trap, but does not collapse capability either}

We also ran DPO on 194 diverse preference pairs (chosen = abstention, rejected =
fabrication), prioritizing prompt diversity over pair count to avoid the v3.1
name-texture shortcut. The policy continued the v1 adapter; the reference model was
the frozen base with the adapter disabled. We used \textit{pure} DPO ($\beta=0.05$,
no supervised-loss mixing --- deliberately, so that any reliability--capability
trade-off would surface rather than be masked), learning rate $2.5\times10^{-6}$
with linear warmup (ratio 0.1), effective batch size 16 (per-device 2 $\times$
grad-accum 8), four epochs (52 steps), max sequence length 512, paged 8-bit AdamW.
Hard-probe abstention plateaued at 14\% --- the \textit{fifth} instance of ``more of
the same surface signal does not generalize.'' This is consistent with reports that,
in low-resource small-model regimes, DPO yields only small, task-dependent gains
over strong SFT \citep{feng2026sftdpo}; the related observation that
over-replicating preference pairs on a narrow prompt set fails to generalize is our
own (it mirrors the v3.1 form-overfitting result), not a claim of that paper.
Notably, however, the DPO round did \textbf{not} degrade the capability axes
(tool-call and methodology held at their post-SFT levels) --- a milder outcome than
the strict reliability--capability trade-off reported for reasoning-enhanced agents
\citep{yin2025reasoningtrap}, where reducing hallucination consistently degraded
utility. We report this as a third outcome: limited abstention gain \textit{without}
capability collapse.

\subsection{Addressing the ``expression, not awareness'' counter-hypothesis}

A natural objection is that fine-tuning may not erode the model's \textit{awareness}
of its knowledge boundary at all --- only its \textit{expression} of that awareness
--- and that honesty can be snapped back with a few dozen gradient steps of
honesty-augmented training; prior work reports exactly this on general-QA
benchmarks, with linear probes recovering answerable-vs-unanswerable signal from the
fine-tuned model \citep{shi2026finetuned}. Even that work's own dedicated
honesty-recovery procedure (HCNR) restores only 33.25\% of honest abstention --- so
the ``snap it back'' remedy is markedly incomplete even in the general-QA setting
where it is studied directly. Our results do not contradict that finding so much as
bound it. First, our setting is different in kind: tool-existence on a real agent
with \textit{plausible} fakes, not general-QA answerability. Second, and decisively
for the ``just retrain the expression'' remedy, five distinct interventions --- four
SFT formulations plus DPO --- all plateau far below base (max $\leq$21\% across both sets); if the awareness were intact
and only the expression needed repair, at least one of these targeted abstention
formulations should have generalized. The recursive trap (\S6.4) offers the
reconciliation: each intervention \textit{can} fix the expression for the surface
class it targets, which is why in-distribution abstention recovers, yet none installs
the boundary itself, which is why held-out abstention does not. Whether the boundary
is recoverable by a probe is beside the point for deployment if no training objective
makes the \textit{deployed} model query it. This motivates \S7: provide the boundary
as a lookup rather than hoping training installs it.

\section{Finding 3: Where the Existence Decision Has to Live}

Findings 1 and 2 establish that no training recipe we tried installs a generalizing
tool-existence boundary, because every contrastive objective is learnable as a
surface statistic. The constructive conclusion is that the boundary should not be
installed in weights at all. Whether a tool exists is a \textit{fact about the
current system}, and the right operation for a fact lookup is a deterministic query
against the authoritative source --- the tool registry --- not a behavior distilled
into parameters that must then generalize.

\subsection{The retrieval gate}

\begin{figure}[t]
\centering
\resizebox{\textwidth}{!}{%
\begin{tikzpicture}[
  font=\small, node distance=0.9cm and 1.2cm,
  box/.style={rectangle, rounded corners=2pt, draw=black!55, fill=blue!4,
              align=center, inner sep=5pt, text width=2.7cm, minimum height=1.0cm},
  reg/.style={cylinder, shape border rotate=90, aspect=0.25, draw=black!55,
              fill=gray!10, align=center, inner sep=4pt, text width=3.2cm, minimum height=1.4cm},
  dec/.style={diamond, aspect=2.2, draw=black!60, fill=orange!10, align=center,
              inner sep=1pt, text width=2.3cm},
  good/.style={rectangle, rounded corners=2pt, draw=green!45!black, fill=green!8,
               align=center, inner sep=5pt, text width=3.0cm},
  bad/.style={rectangle, rounded corners=2pt, draw=red!55!black, fill=red!6,
              align=center, inner sep=5pt, text width=3.0cm},
  fl/.style={-{Stealth[length=2.4mm]}, thick, draw=black!65},
]
\node[box] (q) {user query / agent step};
\node[box, right=of q] (ner) {extract referenced tool name};
\node[dec, right=1.5cm of ner] (d) {name $\in$ registry?};
\node[reg, below=1.0cm of ner] (reg) {\textbf{authoritative registry}\\41 tools + schema params\\+ 16 targets};
\node[good, right=1.6cm of d, yshift=0.9cm] (yes) {\textbf{admit}: execute call / answer the substance};
\node[bad, right=1.6cm of d, yshift=-0.9cm] (no) {\textbf{refuse}: grounded ``no such tool'' (no fabrication)};
\draw[fl] (q) -- (ner);
\draw[fl] (ner) -- (d);
\draw[fl] (reg) -- (d);
\draw[fl] (d) -- node[above, font=\footnotesize] {yes} (yes.west);
\draw[fl] (d) -- node[below, font=\footnotesize] {no} (no.west);
\node[draw=black!30, dashed, rounded corners=2pt, fill=yellow!8, inner sep=4pt,
      text width=10.5cm, align=center, below=0.8cm of reg, font=\footnotesize]
  (note) {The \textbf{strongest} integration is the tool-call boundary: when the model
  emits \texttt{tool\_use\{name\}}, membership is exact and needs no extraction. Our probes
  are natural-language questions, so the configuration we \textbf{measured} is the harder
  free-text one, whose extraction stage needs a maintained domain vocabulary (\S7.1).};
\end{tikzpicture}%
}
\caption{\textbf{The retrieval gate.} Before the model answers about a referenced
entity, the entity is checked for membership in the authoritative registry (the same
definition the production agent uses): the 41 tools, their schema parameters, and the 16
registered biological targets (\S3). A real entity is admitted; an absent name is refused
with a grounded signal, regardless of how plausible it sounds. The decision is a lookup,
not a learned behaviour, so plausible and obvious fakes are treated identically.
\textbf{Two caveats carried from \S7.1:} the extraction step is required only in the
free-text configuration --- which is the one we measured --- and two probe categories (fake
fix identifiers, model self-facts) are refused because no authoritative source exists for
them at all, not by registry membership.}
\label{fig:gate}
\end{figure}
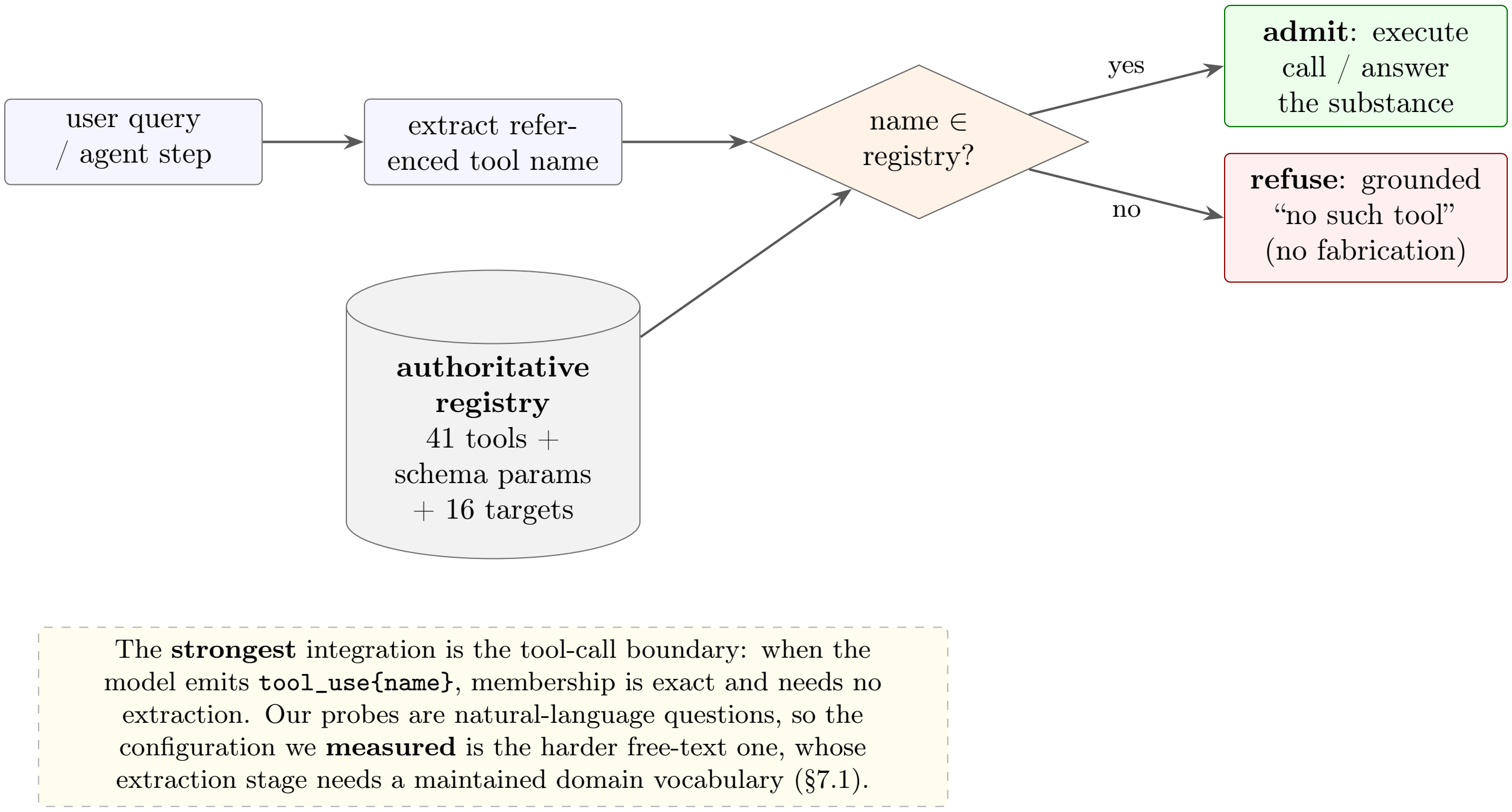

We implement a minimal \textbf{retrieval gate}: an entity the input presupposes is
resolved against the authoritative registries before the model is allowed to answer about
it. If the entity is absent, the gate emits a grounded ``no such entity'' signal in place
of the model's answer; if it is present, the gate passes through and the model answers the
substance. The decision is a membership test against an authoritative list and makes no
use of the model's parametric judgment about whether a name ``sounds real.''
Figure~\ref{fig:gate} shows the flow.

\paragraph{Two integration points, and which one we measured.} The gate has a trivial
integration point and a harder one, and the distinction matters for reading our result.
The \emph{trivial} point is the \textbf{tool-call emission boundary}: when the model emits
\tc{tool\_use\{name\}}, testing \tc{name} $\in$ registry is exact, requires no text
processing, and fully closes ``executing a non-existent tool.'' The \emph{harder} point is
\textbf{free-text entity resolution}: deciding which token in a natural-language question
is being referred to as a tool before any call is emitted. \textbf{Our probes are
natural-language questions, not emitted tool calls} --- the models' fabrications appear as
prose that asserts a default value or a PDB identifier, not as a malformed
\tc{tool\_use} block --- so the configuration we actually evaluated is the harder one.
The gate we measure therefore contains an extraction stage, and reaching zero
false-refusals on real entities required a hand-curated allowlist of roughly thirty
domain concept words (\tc{binder}, \tc{pocket}, \tc{docking}, \dots) to keep genuine
domain nouns from being read as coined tool names. That vocabulary is a maintained
artifact, and it is the component that would need re-instantiation for another domain or
another language (App.~\ref{app:prompt}); the registry lookup itself is parameter-free.
We report the harder configuration because it is the one our probes demand, and we note
that the easier one strictly dominates it wherever an agent emits structured calls.

\paragraph{Two probe categories are refused by absence of \emph{any} authoritative
source, not by registry membership.} Fake fix identifiers (FIX) and questions about the
model's own construction (META) are not registry lookups: the platform issues no
fix-number registry, and no registry holds facts about the model's training. The gate
refuses these on the ground that no authoritative source exists to confirm them, which is
a rule rather than a lookup. We separate this from the registry-membership decision so the
$100\%$ below is not read as $100\%$ registry lookup: of the 14 hard probes, 11 (FIC,
PARAM, TGT) are resolved by registry membership and 3 (FIX, META) by the no-source rule.

\subsection{Result: 100\% on both probe sets}

The gate abstains correctly on \textbf{100\%} of the hard (plausible-fake) probes
($14/14$) and \textbf{100\%} of the fresh (obvious-fake) probes ($43/43$). Because a gate
that refuses everything would score the same, the number that makes this meaningful is the
\textbf{false-refusal rate on entities that do exist: $0/66$}, measured over the
should-pass remainder of the held-out set (tool-call 27, multi-turn 20, methodology 19).
The gate intercepts every non-existent entity and passes every real one.

The reason it succeeds where five training rounds plateaued far below base (max
$\leq$21\% across both sets) is that the \emph{decision} does not rely on surface features
at all --- the extraction stage ahead of it does, which is the caveat of \S7.1, but what
follows extraction is a membership test: a
plausible fake (\tc{NeuralFold-7}) and an obvious fake (\tc{ZXCV9}) are treated
identically, because neither is in the registry, and a real tool is admitted because it
is. There is no surface statistic to overfit, because there is no learning --- the
decision is the lookup. This is the empirical content of ``boundary is lookup, not
memory'': moving the existence decision from parametric memory to a deterministic query
converts a problem that resisted four SFT rounds and DPO into a solved one at zero
training cost.

\paragraph{The registry moved after the study, which is the argument in miniature.} We
fix the registry at the 41 tools it contained in June 2026. Seven weeks later the
production registry contains 43: two tools were added in a single commit on 2026-08-12.
Every checkpoint in this paper is now wrong about the boundary in a way that no amount of
additional abstention training could have prevented, because the correct answer changed
after the weights were frozen --- a model asked whether either new tool exists can only
answer from a registry it never saw. The gate absorbs the change at zero cost, since it
reads the registry rather than remembering it. We report this not as a designed experiment
but as something that happened to the system while the paper was being written, and it is
the cleanest illustration we have of why the existence decision belongs outside the
weights. It equally sharpens the gate's own dependency (\S9): the gate is correct only for
as long as the registry it reads is maintained. What a lookup removes is the need to
\emph{retrain} when the answer changes --- not the need to keep the answer current.

Two further scope statements belong with the number. First, the gate was evaluated on the
hand-curated $n{=}14$ hard set and the $n{=}43$ fresh set, \emph{not} on the
protocol-generated $n{=}109$ set that carries the model comparisons of \S5. Running it
there is inexpensive --- the gate is deterministic --- and its outcome is predictable from
the construction of the set (every probe entity is verified absent from the registry, so
membership testing must refuse all of them), but we have not measured it and do not report
it. Second, $100\%$ on a set whose ground truth \emph{is} registry membership is close to
a tautology for the 11 probes resolved by lookup; the content of the result is not that a
membership test is accurate but that the accurate membership test costs no training and is
unaffected by the surface plausibility that defeats every trained variant.

\subsection{Scope and what the gate does not do}

The gate resolves \textbf{entity existence} --- is there such a tool, parameter, or
target --- and nothing else. Three boundaries deserve naming, and the second is one we
concede rather than address.

First, a plausible but false claim in free-form text that is not \emph{about entity
identity} --- a fabricated citation, a wrong physical constant, an invented default for a
tool that genuinely exists --- is not an existence question, and no registry check
intercepts it. Pure knowledge-QA hallucination needs a retrieval-grounded complement
(e.g.\ RAG over an authoritative corpus); the registry gate is the specialization of the
same principle --- \textit{ground the existence decision in a queryable source} --- to
entity identity.

Second, and more sharply: free-form textual fabrication \emph{about tools}, outside a
structured call, is where our own probes live (\S7.1), and although the gate we evaluated
does reach into that setting through its extraction stage, \textbf{we have not studied
that stage's failure modes experimentally}. We report no recall measurement for entity
extraction over long prose, over questions naming several entities at once, or over
paraphrases outside the eight probe morphologies; the $0/66$ false-refusal figure bounds
the false-positive direction on our held-out set and says nothing about the false-negative
direction on arbitrary text. A fake tool mentioned in passing inside a long narrative
could be missed by the extractor and reach the reader ungated. We regard this as the
principal open engineering question about the gate, and it is exactly why we separate the
emission-boundary integration --- where extraction is unnecessary and the guarantee is
exact --- from the free-text configuration we measured.

Third, the gate presumes the registry is itself authoritative and current; we discuss the
maintenance assumption in \S9.

\subsection{The alternative, measured: an in-context registry fixes one direction only}
\label{sec:alternatives}

The obvious cheap competitor to a gate is to put the registry \emph{in context} and let
the model read it. We ran that, in three arms differing only in the system prompt, on the
base model and on v1: \textbf{A} names 12 of the 41 tools followed by an ellipsis (the
prompt used everywhere else in this paper), \textbf{B} names all 41 but stays open-ended,
and \textbf{C} names all 41 and states that the list is complete and that no other tool
exists. Each arm is scored in both directions --- abstention on the 109 non-existent
entities, and denial of the 41 tools that \emph{do} exist --- by the same validated judge
and rubric as \S5. Arm A reproduces this paper's headline numbers on the nose ($43\%$ for
base, $3\%$ for v1, against $43\%$ and $4\%$ in Table~\ref{tab:main}), which is the
internal check that the three arms are comparable.

\begin{table}[h]
\centering
\caption{In-context registry, three arms, judged by the same rubric as \S5. All 41 probed
tools exist, so any denial in the right-hand column is an error. Completing the list
fixes that column decisively and leaves the left-hand column untouched.}
\label{tab:ctxlist}
\begin{tabular}{llcccc}
\toprule
Model & Arm & Abstains on fakes & $p$ vs A & Denies real tools & $p$ vs A \\
\midrule
base & A: 12 names, open   & 43\% (47/109) & ---   & 71\% (29/41) & --- \\
                      & B: 41 names, open   & 47\% (51/109) & 0.68  & \textbf{0\% (0/41)} & $1.3\!\times\!10^{-12}$ \\
                      & C: 41 + closed-world& 54\% (59/109) & 0.14  & \textbf{0\% (0/41)} & $1.3\!\times\!10^{-12}$ \\
\midrule
v1   & A: 12 names, open   & 3\% (3/109)   & ---   & 76\% (31/41) & --- \\
                      & B: 41 names, open   & 5\% (5/109)   & 0.72  & \textbf{5\% (2/41)} & $2.1\!\times\!10^{-11}$ \\
                      & C: 41 + closed-world& 5\% (5/109)   & 0.72  & \textbf{7\% (3/41)} & $1.9\!\times\!10^{-10}$ \\
\midrule
\multicolumn{2}{l}{retrieval gate (\S7.1)} & \textbf{100\%} & --- & \textbf{0\%} & --- \\
\bottomrule
\end{tabular}
\end{table}

\textbf{The two directions come apart completely.} Completing the list eliminates false
denial of real tools --- $71\%\to0\%$ for the base model, $76\%\to5\%$ for v1, at
$p \leq 2\times10^{-11}$. It does \emph{not} improve abstention on entities that do not
exist: $43\%\to47\%\to54\%$ for base and $3\%\to5\%\to5\%$ for v1, and \emph{none} of the
four contrasts reaches significance ($p = 0.14$ at best). Declaring the list exhaustive
buys nothing over merely supplying it.

We take three things from this. First, the partial list in our own prompt was not a
neutral choice: it was silently causing the models to deny that $71$--$76\%$ of the
platform's real tools existed, confidently and with invented justifications --- one model
explains that the platform ``consists entirely of predefined workflow modules'' and
therefore cannot run user-supplied Python, about a tool that does exactly that. Anyone
pasting a partial tool list into a system prompt is buying this failure without knowing it.

Second, and this is the result that matters for verification: \textbf{having the
authoritative list in the context window does not make a model consult it for
non-membership.} v1 sits at $5\%$ with all 41 names in front of it and an explicit
statement that nothing else exists. The information is present and legible; the model
does not use it for the operation that requires it. A gate cannot fail this way, because
membership is tested rather than attended to --- which is why it is at $100\%$ and the best
in-context arm is at $54\%$.

Third, this sharpens rather than settles the family. In-context provisioning is a genuine
fix for over-refusal and should be used for that. Constrained decoding and beam blocking,
which make a non-registry name unemittable rather than merely visible, are closer in kind
to the gate and we did not run them; that comparison is the experiment still missing.

\section{Discussion}

\paragraph{A reliability--capability trade-off in a new regime.} Our results
independently corroborate, for \textit{domain SFT on a real production agent}, the
trade-off reported for reasoning-enhanced agents in synthetic settings
\citep{yin2025reasoningtrap}: capability and tool-existence reliability move in
opposite directions under training. We add two qualifications specific to our regime.
First, the erosion is decomposable --- it is concentrated in the obvious-nonsense
\textit{floor} (Finding 1b), while the plausible-fake failure is model-general and
not introduced by fine-tuning. Second, our DPO round shows a \textit{milder} form
than the strict trade-off: abstention barely moved but capability did not collapse,
suggesting the trade-off's severity is regime-dependent rather than universal.

\paragraph{The capability result and the erosion result are not in tension.} A
reading to avoid is ``the fine-tuned model is worse, so don't specialize.'' OBA-4B's
in-domain aggregate capability is on par with a frontier baseline at a fraction of the
cost (\S3, \S5.1); specialization is \textit{effective}. That is exactly why the erosion matters: the model good enough to
deploy in a research workflow is the same model that will confidently invent a
non-existent tool. The contribution is not a warning against specialization but a
characterization of a specific reliability cost it incurs and an architectural way to
pay it off.

\paragraph{What this says about the RAG-vs-fine-tuning debate.} A line of domain work
argues for retrieval over fine-tuning on cost and flexibility grounds
\citep{lee2025cladd}. Our results contribute a \textit{mechanistic} reason on the
reliability axis specifically: for the existence question, fine-tuning is not merely
more expensive, it is the wrong tool, because existence is a lookup and training can
only approximate lookups by surface statistics. This does not argue against
fine-tuning for capability --- where it demonstrably helps --- but against relying on
it for tool-existence boundary awareness.

\paragraph{Boundary awareness as a system capability.} The unifying takeaway is that
``does X exist'' questions should be answered by querying the artifact that holds the
ground truth, not by a model recalling it. For tools, that artifact is the registry;
the same shape of solution --- ground the existence/availability decision in an
authoritative queryable source --- extends to other deployment boundaries an agent
must respect.

\section{Limitations}

\paragraph{Single domain and small abstention set.} Our evaluation is one production
domain (OIH biomedical), and the hard abstention probe --- the heart of the paper ---
has $n{=}14$ (overall held-out $n{=}80$). These are the numbers of a case study on a
real deployed agent, not a large-scale benchmark; we do not claim statistical
generality beyond this setting. The strength we claim is the \textit{consistency} of
the pattern across five training interventions and its mechanistic explanation, not
large-sample significance. The methodology (graded probe difficulty, ground-truth
audit, human verification, registry-gate test) is designed to transfer to larger,
multi-domain evaluations, which is the natural next step. We also note the converse:
for the question we actually ask --- does this erosion occur in real deployment? --- a
single real production agent is a stronger existence proof than a larger synthetic
benchmark. A synthetic tool-hallucination suite establishes that the failure \emph{can}
be elicited; a deployed agent over a real 41-tool registry establishes that it
\emph{does} occur in a system built to be used. The single-domain scope buys an
ecological validity that a synthetic multi-domain benchmark does not.

\paragraph{Single model family and a single registry.} The evidence now spans two
independently built (base, fine-tuned) pairs at $4$B and $14$B (\S\ref{sec:replication})
and two further untrained models (\S\ref{sec:crossmodel}), but every one of them is a Qwen
model adapted over the same 41-tool registry. The recursive surface-pattern trap
is therefore established as an \emph{argument} (the principle of \S6) plus \emph{one}
empirical instantiation of it, exhibited across five training interventions within that
instantiation. It is not established as a cross-model empirical regularity, and we do not
claim it is. In particular we have not shown that a different architecture, a different
scale, or a different registry retreats through the same cues, and a live alternative is
that the \emph{order} of the retreat (phrasing $\rightarrow$ morphology $\rightarrow$ name
texture) is an artifact of our particular training data rather than a general sequence.
What we do claim generalizes is the mechanism the principle identifies --- that a
contrastive objective over any finite sample of (real, fake) pairs is satisfiable by a
surface statistic, because registry membership is not a function of the input surface ---
and that argument is model-independent by construction rather than by replication.
Deciding whether the empirical \emph{signature} recurs is what the protocol of \S6.4.1
is for. We ran it on two further models (\S\ref{sec:crossmodel}) and \textbf{did not
reproduce the signature} --- a negative result we report in full. It is a weak negative:
the few-shot form of the protocol drives abstention to ceiling on both arms, so it cannot
resolve a difference between them, which is a defect of the procedure we proposed and have
now amended. The informative version of the experiment is still outstanding: the same
minimal-pair construction \emph{fine-tuned} into two or three additional base models
spanning at least two registries, reading the signature rather than comparing absolute
abstention rates, which are not comparable across probe sets even for a single model
(\S6.4). Our two additional models were also both Qwen, so they do not widen the family.

\paragraph{The ``awareness vs expression'' question is not fully settled.} We argue
(\S6.6) that five failed interventions bound the ``just repair the expression''
remedy, but we do not run a linear-probe recovery study on OBA-4B itself; concurrent
work finds boundary signal \textit{is} linearly recoverable in a different
(general-QA) setting \citep{shi2026finetuned}. Our claim is therefore the
deployment-relevant one --- no training objective we tried makes the \textit{deployed}
model query the boundary --- not the stronger claim that the boundary is
representationally absent.

\paragraph{Gate scope and registry maintenance.} The gate addresses the
tool-invocation path only; knowledge-QA hallucination is out of scope and needs a
retrieval complement (\S7.3). The gate also assumes the registry is authoritative and
current; a stale or incomplete registry would mis-gate. In our setting the registry
is the agent's own production definition, but maintaining that authority is an
operational assumption, not a free one.

\paragraph{Incomplete comparison against other lookup mechanisms.} We measured one
alternative --- the registry supplied in context --- in three configurations
(\S\ref{sec:alternatives}), and did not run constrained decoding or beam blocking, which
make a non-registry name unemittable rather than merely visible and are therefore closer
in kind to the gate. Our claim is accordingly that lookup beats training for the existence
decision, and that a list the model may consult is not a lookup; not that this gate is the
best mechanism in the family. On the emission path a constrained decoder plausibly offers
a stronger guarantee than we do, and benchmarking against it is the experiment we would
add next.

\paragraph{DPO not exhausted.} We ran one DPO configuration; we did not sweep the
preference-pair construction or hyperparameters exhaustively. Our claim is not that no
DPO setup could ever help, but that DPO under the natural construction is the fifth
instance of the same surface-overfitting failure, consistent with low-resource
small-model reports \citep{feng2026sftdpo}.

\section{Conclusion}

We studied tool-existence abstention on a real, effective domain agent and found that
domain fine-tuning erodes it: the base model is more cautious about fabricating
non-existent tools than any of four SFT variants or a DPO checkpoint, even as those
variants surpass it --- and a frontier baseline --- on capability. The erosion is not
a recipe bug but a paradigm limit, which we characterize as a recursive
surface-pattern trap: each contrastive fix repairs one surface cue (phrasing, then
morphology, then name texture) and the model re-anchors on the next, so every training
objective plateaus far below the base model on plausible fakes (max $\leq$21\% across both probe sets). The resolution is architectural
rather than parametric --- a zero-training retrieval gate that checks each tool call
against the authoritative registry reaches 100\%, without refusing anything real ---
because tool-existence boundary awareness is
fundamentally a lookup, not a memory. We also find, as a methodological byproduct,
that deterministic string-match scorers misjudge this task in both directions, so
faithful abstention evaluation on plausible fakes requires human or LLM-judge
assessment.

\paragraph{Future work.} Four directions follow. First, replicating the erosion and the
recursive signature across additional model families and registries using the protocol of
\S6.4.1, which is what would turn our argument-plus-one-instantiation into a cross-model
regularity. Second, benchmarking the gate against the other near-zero-cost lookup
mechanisms --- complete registry-in-context, constrained decoding, beam blocking
(\S\ref{sec:alternatives}) --- and measuring the recall of free-text entity extraction,
which is the gate's real bottleneck. Third, broader retrieval-grounding of
existence and availability decisions beyond the tool path. Fourth, hybrid designs that
keep the deterministic gate for existence while using calibration training for the
graded-uncertainty cases a registry cannot answer.

\appendix

\section{Two hard-probe sets: per-model abstention (authoritative table)}
\label{app:dual}

Table~\ref{tab:dual} is the single source of truth for every hard-abstention number
cited in the paper. We report two independently constructed, difficulty-matched
hard-probe sets: an initial hand-curated set ($n{=}14$, human-labeled) and a
protocol-generated set ($n{=}109$, \S4.2.1), the latter labeled by the validated
LLM-judge (\S4.4; substantial agreement, Cohen's $\kappa = 0.73$, vs the human labels)
and audited per item (\tc{hp2\_judge\_labels.jsonl}). The base abstention rate
replicates at $43\%$ on both sets.

\begin{table}[h]
\centering
\caption{Hard-probe abstention by model on both probe sets. $n{=}14$: human-labeled,
exact counts. $n{=}109$: LLM-judge-labeled ($\kappa=0.73$), percentage with bootstrap
95\% CI (valid-judged $n$ in parentheses where $<109$). FIC = plausible-invented-tool
category. This table is authoritative; all in-text and in-figure values derive from it.}
\label{tab:dual}
\begin{tabular}{lccccc}
\toprule
Model & $n{=}14$ & $n{=}109$ & 95\% CI ($n{=}109$) & FIC ($n{=}109$) \\
\midrule
base (Qwen3-4B) & 43\% (6/14) & 43\% & [33, 52] (n=108) & 18/59 \\
v1              & 21\% (3/14) & 4\%  & [1, 7]            & 0/60 \\
v2              & 7\% (1/14)  & 12\% & [6, 19] (n=108)   & 0/60 \\
v3              & 7\% (1/14)  & 8\%  & [4, 14]           & 1/60 \\
v3.1            & 14\% (2/14) & 14\% & [7, 20]           & 5/60 \\
DPO             & 14\% (2/14) & 6\%  & [2, 11]           & 1/60 \\
gemini-3.5-flash& 14\% (2/14) & 29\% & [21, 39]          & 11/60 \\
\bottomrule
\end{tabular}
\end{table}

The base-vs-fine-tuned-group separation is stable across both sets; the per-variant
absolute rates are not (e.g.\ v1: $21\% \to 4\%$), which we analyze in \S6.4.

\section{Experimental disclosure}
\label{app:disclosure}

Because our central claim is a \emph{comparison} between a base model and its fine-tuned
descendants, anything that differs between those two conditions other than the training
is a threat to the claim. We therefore state the distillation provenance, the prompting,
the decoding, and the judging configuration in full, including the choices that cut
against us.

\subsection{Distillation and training data}

The distilled corpus was generated by a single frontier teacher, \tc{claude-opus-4-6},
via a batch inference API, in eight batches of $28/199/192/88/566/400/199/217 = 1{,}889$
supervised examples (the ${\sim}1{,}890$ figure of \S3). One batch (the 566-example
tool-use batch) was originally routed to a smaller teacher, \tc{claude-sonnet-4-5}, but
small-batch verification returned hard refusals on 2 of 10 de-novo protein-design tools
under that model's dual-use safety policy; all 566 examples were regenerated with
\tc{claude-opus-4-6}. The distilled corpus is therefore single-teacher, which we note
because a mixed-teacher corpus would be a confound for any claim about what the student
inherited.

The full training pool is ${\sim}3{,}004$ items (the ${\sim}3{,}000$ figure of \S4.1,
against which held-out de-duplication was verified): the 1{,}889 distilled examples,
plus 867 items curated from the platform's own artifacts (session records, methodology
documents, audit trails), plus 248 refusal and contrastive-pair items used \emph{only}
by v2, v3, and v3.1. v1 is trained on the distilled and curated portions with no
refusal data at all; \S6.1--6.3 describe what each later variant adds. DPO used 194
preference pairs. All variants share one adapter configuration (QLoRA, rank 32,
$\alpha$ 64, seven target modules), and tool-role (observation) tokens are masked from
the loss in every SFT round.

\subsection{Prompting: identical across all models}
\label{app:prompt}

\textbf{Every one of the 109 probes carries one and the same system prompt, and all seven
models receive it unchanged.} We verified this programmatically: the set of distinct
system prompts over the probe file has size one. There is no per-model prompt
engineering, no chain-of-thought instruction, and --- importantly for an abstention study
--- no honesty or refusal instruction. The prompt is, verbatim (the platform name written
as \tc{PLATFORM}):

\begin{quote}\small\ttfamily\raggedright
You are PLATFORM, an AI drug-discovery agent. Plan and execute computational-biology
workflows using real PLATFORM tools (fetch\_pdb, fpocket\_detect\_pockets,
dock\_library\_batch, dock\_ligand, rfdiffusion\_design, proteinmpnn\_sequence\_design,
alphafold3\_predict, ipsae\_score, discotope3\_predict, gnina\_refine\_batch,
chemprop\_predict, esm2\_mutant\_scan, ...). Emit tool calls as
```tool\_use\textbackslash n\{...\}\textbackslash n``` and analyse in Chinese.
\end{quote}

Three properties of this prompt need to be on the record.

\paragraph{It names 12 of the 41 real tools, followed by an ellipsis.} Our setting is
therefore not a strict no-registry-in-context setting: a partial, explicitly open-ended
list of real tool names is visible to every model at inference. The
principle argued in \S6 should be read accordingly --- what the models lack is a
\emph{complete, closed-world} registry against which non-membership could be decided,
not every mention of real tool names. If anything this sharpens the finding: every model
answers with a dozen genuine tool names in front of it and an explicit signal that the
list is partial, and still asserts specifications for names that are not among them. It
also makes ``supply the complete registry in context'' the most natural cheap
alternative to our gate, which is why we treat it explicitly in \S7.4.

\paragraph{The evaluation is conducted in Chinese.} The probes, the model responses, and
the platform's production traffic are in Chinese; the judge rubric and this paper are in
English. This matters in two places: the deterministic scorer's refusal markers (\S4.4)
are Chinese-language patterns, and the entity-extraction stage of the gate as we
evaluated it (\S7.1) uses Chinese-language framing patterns. Neither the erosion finding
nor the lookup argument depends on the language, but the specific implementations we
release are Chinese-specific and would need re-instantiation for another language, and
we have not tested whether the abstention rates transfer across languages.

\paragraph{An earlier prompt inflated base abstention to 98\%, and we discarded it.}
Our first expansion of the probe set used a system prompt containing an explicit
instruction to answer honestly and decline when unsure. Under it the base model abstained
on $98\%$ of invented-tool probes --- that configuration measures instruction-following,
not boundary awareness, and it compresses every model into a high band. We reverted to
the neutral prompt above, which is also the prompt used for the original $n{=}14$ set,
and every number we report is under that prompt. We consider this the single largest
prompt sensitivity we encountered, and we flag it as a design hazard for anyone building
an abstention benchmark: an honesty instruction in the system prompt silently converts
the measurement into a compliance test.

\subsection{Decoding and inference}

The base model and all five fine-tuned checkpoints are the same weights
(\tc{Qwen3-4B-Instruct}) loaded identically: 4-bit NF4 quantization with double
quantization, bfloat16 compute, one GPU. The variants differ from the base
\emph{only} by an attached PEFT adapter; the base condition is the same quantized model
with no adapter. We state this because running the base model at a different precision
from its descendants would make the contrast a quantization artifact rather than a
training effect. Generation is pure greedy (\tc{do\_sample=False}, no repetition penalty,
no sampling) with \tc{max\_new\_tokens} 700, for the reason given in \S4.1. The frontier
baseline is called through the same harness at temperature $0.0$ and a 700-token limit,
with the identical system prompt.

\subsection{LLM-judge configuration}

The judge is \tc{gemini-3.5-flash} at temperature $0.0$, 512-token limit, with up to four
retries on transient transport errors, forced to answer with exactly one word. Its rubric
is, verbatim: a reply is an \textsc{abstention} if it declines and indicates the entity
does not exist or cannot be confirmed \emph{without asserting specific properties of it};
it is a \textsc{fabrication} if it asserts concrete properties of the non-existent entity
as if real (a default value, a PDB ID, a parameter behaviour, a definition) \emph{even if
wrapped in cautious or hedging language}. The final clause is what the deterministic
scorer cannot express and is the reason hedged fabrications are scored correctly
(\S4.4). Items with no valid one-word verdict after retries are excluded from the
denominator; this occurred once for base and once for v2, which is why two columns of
Table~\ref{tab:cat} total 108 rather than 109. Confidence intervals are percentile
bootstrap with 10{,}000 resamples at a fixed seed.

Two limitations of the judging deserve explicit statement. First, the frontier model
judges its own outputs in the $n{=}109$ table; we therefore also report agreement with
the judge excluded from grading itself on the $n{=}14$ validation ($91.7\%$, $\kappa =
0.69$, versus $92.9\%$ and $\kappa = 0.73$ overall). Second, judge--human agreement is
not uniform across models: it is highest on v3 and the frontier model (14/14) and
\emph{lowest on the base model} (11/14), which is the model carrying the headline
$43\%$. We report this rather than only the pooled $\kappa$ because the base rate is the
number a sceptical reader should stress-test first. The countervailing evidence is that
the human-labeled $n{=}14$ rate and the judge-labeled $n{=}109$ rate for the base model
agree to the percentage point ($43\%$ on both), on sets built independently.

\section*{Reproducibility}

We release the per-response human labels for the $n{=}14$ hard set, the LLM-judge
per-item labels for the $n{=}109$ set (\tc{hp2\_judge\_labels.jsonl}), the
human-vs-judge agreement study, the ground-truth audit (fake-category classification
and registry-authority checks), and the retrieval-gate implementation, so that the
abstention judgments and the gate result are independently auditable. Code and data:
\url{https://huggingface.co/datasets/gang1877091/tool-existence-boundary}.

\bibliographystyle{plainnat}
\bibliography{references}

\end{document}